%% file: CameraReady2027.tex
\documentclass[letterpaper]{article} 
\usepackage{aaai2027}  
\usepackage[hyphens]{url}  
\usepackage{graphicx} 
\usepackage{natbib}  
\usepackage{caption} 
\usepackage{algorithm}
\usepackage{algorithmic}

\usepackage{booktabs}

\usepackage{amsmath}
\usepackage{amsfonts}
\usepackage{amssymb}
\usepackage[table,dvipsnames]{xcolor}
\usepackage{pifont}
\usepackage{multirow}
\usepackage{xcolor}
\newcommand{\cmark}{\ding{51}}

\newcommand{\upmark}[1]{%
  \hspace{0.03em}%
  \raisebox{-0.30ex}{%
    \scalebox{0.62}{\textcolor{Red}{$\uparrow$#1}}%
  }%
}

\title{Distributional Residual Adaptation for Open-Vocabulary Segmentation}

\author{
    Jianhua Yang\textsuperscript{\rm 1}\equalcontrib,
    Puze Wang\textsuperscript{\rm 2}\equalcontrib,
    Junhui Yin\textsuperscript{\rm 3}\corresponding,
    Muyi Sun\textsuperscript{\rm 2}, \\
    Man Zhang\textsuperscript{\rm 2},
    Shengfeng He\textsuperscript{\rm 4},
    Xinyu Zhang\textsuperscript{\rm 5}
}
\affiliations{
    \textsuperscript{\rm 1} New Laboratory of Pattern Recognition (NLPR), Institute of Automation, Chinese Academy of Sciences\\
    \textsuperscript{\rm 2}Beijing University of Posts and Telecommunications \quad
    \textsuperscript{\rm 3}University of Science and Technology Beijing\\
    \textsuperscript{\rm 4}Singapore Management University  \quad
    \textsuperscript{\rm 5}University of Auckland\\
    jianhua.yang@cripac.ia.ac.cn, \{tikitaka, muyi.sun, zhangman\}@bupt.edu.cn, \\ junhuiyin23@gmail.com, shengfenghe@smu.edu.sg, xinyu.zhang@auckland.ac.nz
    
}
\begin{document}

\maketitle

\input{sec/0_abstract}


\input{sec/1_intro}
\input{sec/2_related_work}
\input{sec/3_method}
\input{sec/4_experiments}
\input{sec/5_discussion}
\input{sec/6_conclusion}

\bibliography{aaai2027}

\clearpage
\appendix

\setcounter{secnumdepth}{2}
\renewcommand{\thesection}{\Alph{section}}
\renewcommand{\thesubsection}{\thesection.\arabic{subsection}}

\twocolumn[
    \begin{center}
        {\LARGE\bfseries Supplementary Material\par}
    \end{center}
    \vspace{1em}
]


\input{sec/7_appendix}



\end{document}

%% file: sec/0_abstract.tex
\begin{abstract}
Open-vocabulary semantic segmentation (OVSS) inherits broad category generalization from vision-language models, but remains fragile under test-time corruptions that distort dense visual features. Existing adaptation methods often update models, memories, or prototypes using isolated high-confidence predictions. In dense prediction, these predictions can be confidently wrong, leading to noisy updates and semantic drift. We observe that, despite strong perturbations to individual patch tokens, reliable tokens from the same category often preserve a coherent distribution around a stable semantic center. Based on this observation, we propose \emph{Distributional Residual Adaptation} (DRA), a test-time adaptation framework that models each category as a residual distribution anchored by its frozen CLIP text prototype. DRA decomposes target-domain shift into a cross-modal residual that corrects text-vision misalignment and a category-specific visual residual that captures shifted feature structure around the calibrated anchor. To estimate these residuals robustly, DRA uses promptable masks as spatial supports, verifies their semantic and geometric consistency, and retains reliable inner tokens. Online EM estimates visual residuals, while a GRPO-style group-relative objective calibrates the cross-modal residual from verified regions. The resulting category distributions serve directly as Gaussian discriminants for dense prediction. Experiments on clean and corrupted OVSS benchmarks show that DRA consistently outperforms existing test-time adaptation methods. Code and the extended appendix are available at \url{https://github.com/skywalker11111/DRA}.

\end{abstract}

%% file: sec/1_intro.tex
\section{Introduction}
\label{sec:intro}

\begin{figure}[tb]
    \centering
    \includegraphics[width=\linewidth]{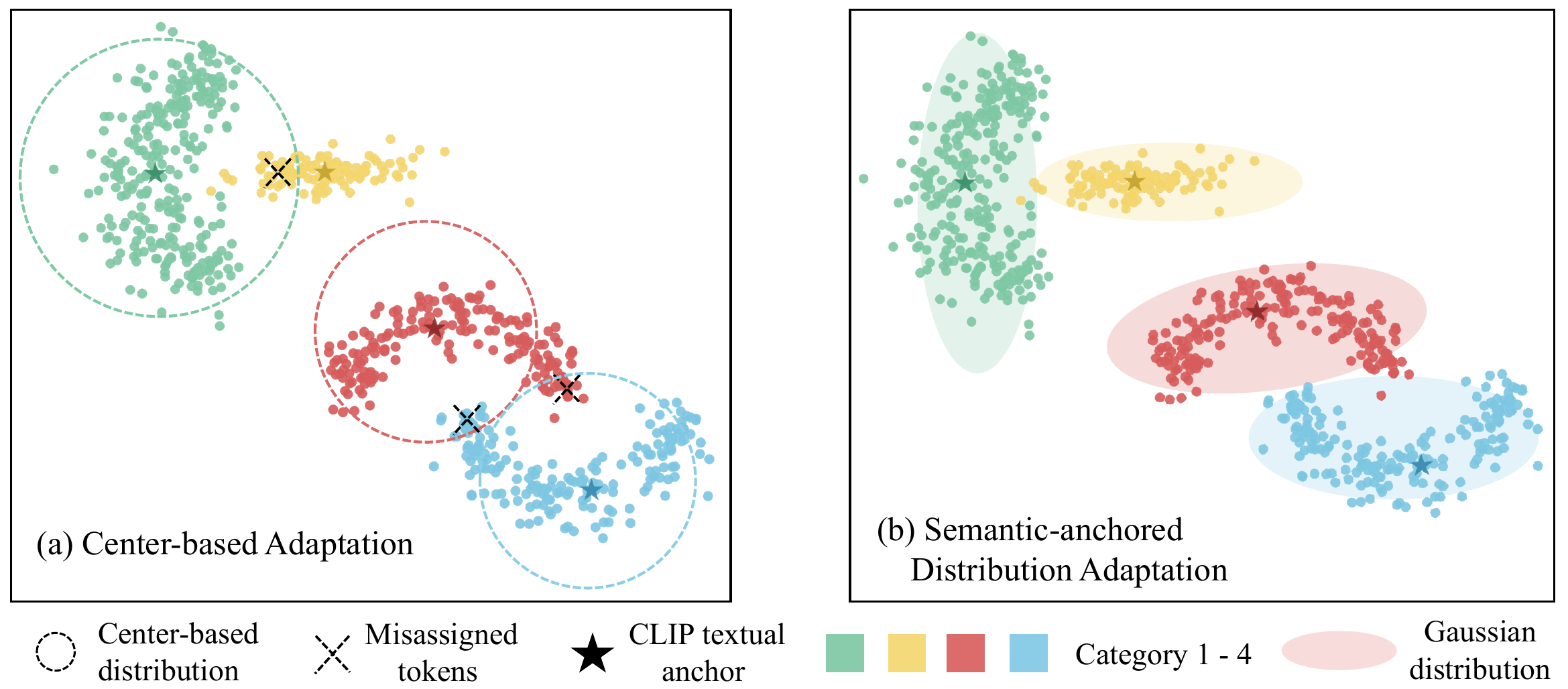}
    \vspace{-0.6cm}
\caption{Motivation for semantic-anchored distribution modeling.
(a) Center-based adaptation represents each category by a single prototype and assigns tokens by nearest-center matching. When class features are anisotropic and overlapping, these center-induced boundaries misalign with the underlying distributions, causing assignment errors.
(b) DRA preserves CLIP text prototypes as semantic anchors and models the target feature distribution around each anchor. Its distributional discriminant separates overlapping categories using class-level statistics rather than distance alone.
}
    \label{fig:qualitative}
    \vspace{-0.3cm}
\end{figure}

Open-vocabulary semantic segmentation (OVSS) assigns pixel-level semantic labels from an arbitrary set of textual categories. Vision-language models (VLMs), such as CLIP~\citep{radford2021learning} and ALIGN~\citep{jia2021scaling}, enable this setting by learning transferable visual-semantic representations from large-scale image-text pairs, allowing generalization to unseen categories without pixel-level supervision. Recent methods further improve dense localization by refining the spatial features and patch-level correspondences of pretrained VLMs within each test image~\citep{sun2025cliper,yang2025resclip,zhang2025corrclip}. Despite this progress, OVSS remains highly sensitive to test-time domain shifts, including adverse weather, sensor noise, blur, and digital artifacts, which distort dense visual features and substantially degrade segmentation performance.

Existing approaches to test-time adaptation for VLMs follow two main directions. The first updates model parameters~\citep{wang2021tent,osowiechi2024watt} or soft prompts~\citep{shu2022test,sharifdeen2025tpt} using unlabeled test samples. MLMP~\citep{noori2026test}, for example, extends this strategy to dense prediction through uncertainty-aware intermediate features and multi-prompt entropy minimization. Although effective, such methods require iterative backpropagation and can reinforce confidently incorrect predictions under severe corruption. Thus, another direction keeps the VLM backbone frozen and stores test-time information in external memories~\citep{karmanov2024efficient}, evolving
prototypes~\citep{zhang2024dual}, or probabilistic
class statistics~\citep{dai2025free,zhou2025bayesian,zhang2026backpropagation}. However, these methods typically update from individual high-confidence tokens or summarize each category with a single prototype. In dense open-vocabulary prediction, where multiple categories coexist within an image, corrupted patches can remain confidently misclassified. Token-wise selection therefore ignores the shared structure of intra-class features and makes adaptation vulnerable to noisy updates and semantic drift.

To understand this limitation, we examine how corruptions affect dense VLM representations. Most common corruptions are semantic-preserving: they alter local appearance without changing category identity. Their effects are also spatially non-uniform, so different patches from the same object may be perturbed to different degrees. As a result, individual patch tokens can move far from their corresponding textual prototypes and receive inconsistent predictions. Figure~\ref{fig:qualitative}(a) illustrates this behavior through scattered predicted labels. Yet, when the same tokens are grouped by ground-truth category, reliable intra-class tokens remain organized around a stable semantic center, while heavily corrupted tokens appear as outliers, as shown in Figure~\ref{fig:qualitative}(b). This suggests that corruption often disrupts token-level assignments before it destroys category-level feature organization. Effective adaptation should therefore recover class distributions from reliable groups of tokens, rather than trust isolated predictions or freely move semantic prototypes.

Motivated by this observation, we propose \textbf{D}istributional \textbf{R}esidual \textbf{A}daptation (DRA), a source-free and label-free test-time adaptation framework for OVSS. DRA starts from the premise that frozen CLIP text prototypes already encode stable category semantics. Adaptation should therefore estimate how target-domain visual features deviate from these references, rather than relearn the semantics themselves. Accordingly, DRA represents each category as a semantic-anchored residual distribution and decomposes target-domain shift into two complementary components. A text-side \textit{cross-modal residual} corrects systematic text-vision misalignment, while a category-specific \textit{visual residual} captures the target-domain feature distribution around the calibrated anchor. The former is estimated from region-level evidence, which is more suitable for semantic calibration, whereas the latter is estimated from token-level evidence, which captures intra-class variation. This decomposition preserves open-vocabulary semantics while adapting class distributions to the evolving test stream.

The key challenge is to estimate these residual distributions without target labels or reliable dense pseudo-labels. DRA uses promptable masks only as spatial supports, not as semantic annotations. Candidate masks are generated from category response regions, verified by semantic and geometric consistency, and filtered to retain only reliable inner tokens. These tokens drive a semantic-anchored online expectation-maximization procedure that estimates category-specific visual residuals, class priors, and shared corruption statistics. Further, a lightweight TextResidue module uses group-relative regional quality to conservatively calibrate the text-side residual without introducing any additional parameter updates to the VLM encoder. DRA coordinates the two updates to preserve accumulated target-domain statistics while preventing visual centers from drifting away from their semantic anchors. The resulting category distributions serve directly as Gaussian discriminants for dense prediction.

We evaluate DRA on seven clean OVSS settings and their corrupted counterparts. Without source data, target labels, or additional backbone updates, DRA consistently improves over the strong MLMP baseline~\citep{noori2026test}, with average mIoU gains of 5.08\% on clean data and 2.76\% under corruption. The main contributions are as follows:
\begin{itemize}
    \item We reveal a key property of corrupted dense VLM features: although individual patch tokens may be strongly displaced, reliable tokens from the same category often retain coherent class-level structure. This finding supports distributional adaptation over token-wise confidence filtering or single-prototype updates.
    \item We introduce Distributional Residual Adaptation (DRA), which models each category as a distribution anchored to its frozen text prototype and decomposes domain shift into cross-modal and category-specific visual residuals. 
    \item We develop a mask-supported estimation scheme that uses verified inner tokens for online expectation-maximization (EM) and region-level evidence for GRPO-guided text calibration, without treating masks as semantic labels.
    \item Extensive experiments on clean and corrupted OVSS benchmarks show consistent improvements over a strong test-time adaptation baseline without source data, target labels, or additional backbone updates.
\end{itemize}

%% file: sec/2_related_work.tex
\section{Related Work}

\noindent\textbf{Open-Vocabulary Semantic Segmentation.}
OVSS extends dense prediction~\cite{long2015fully,he2019knowledge,zhang2018context,wang2020deep,he2020learning} beyond a fixed set of categories by transferring the semantic knowledge of pretrained vision-language models. Existing approaches can be broadly grouped into fully supervised, weakly supervised, and training-free methods. Fully supervised methods \cite{liang2023open,han2023open,lin2025invseg} adapt vision-language representations using pixel-level annotations, while weakly supervised approaches \cite{cha2023learning,luo2023segclip,xing2023rewrite,xu2022groupvit,sun2024vrp} learn dense visual-semantic correspondence from image-level labels or text-image pairs. In contrast, training-free methods \cite{barsellotti2024fossil,corradini2025freeseg,wang2024sclip,bousselham2024grounding,hajimiri2025pay} preserve pretrained encoders and improve dense localization by refining CLIP's spatial-semantic correspondence at inference time. Despite their strong zero-shot generalization, these methods generally process each image independently with static category representations and thus cannot account for corruption-induced shifts in dense visual features. \emph{Our method further adapts semantic-anchored class distributions online to mitigate the effects of corruption on dense features, without altering the underlying OVSS backbone}.

\noindent\textbf{Test-time Adaptation for VLMs.}
TTA aims to improve the generalization of pretrained VLMs
under distribution shifts using only unlabeled test
samples~\cite{yin2026okgraph,yin2026test}. Existing methods mainly follow two paradigms. Optimization-based methods, such as TPT \cite{shu2022test}, WATT \cite{osowiechi2024watt}, and CLIPArTT \cite{a2025clipartt}, adapt prompts, model parameters, or cross-modal representations during inference, but often require repeated backpropagation and are sensitive to noisy predictions. Knowledge-accumulation methods, including TDA \cite{karmanov2024efficient}, DMN \cite{zhang2024dualmemory}, and DPE \cite{zhang2024dual}, reuse target information through dynamic memories or evolving prototypes. For dense prediction, MLMP \cite{noori2026test} first extends TTA to OVSS with uncertainty-aware dense features and multi-prompt entropy minimization. However, existing methods either optimize from potentially unreliable predictions or summarize target knowledge with discrete samples/prototypes, lacking explicit modeling of corrupted class-conditional dense feature distributions. \emph{Our framework instead constructs reliability-filtered regional observations and adapts semantic-anchored residual distributions without introducing additional updates to the VLM encoder}.

\noindent\textbf{Distribution Learning.}
Distribution-based adaptation represents target knowledge through class-conditional statistics rather than isolated samples or single prototypes. Classical Gaussian discriminant analysis and expectation--maximization (EM) provide the foundation for estimating latent class distributions \cite{hastie1996discriminant,dempster1977maximum}. Recent test-time adaptation methods extend this principle to vision-language models by updating Gaussian or probabilistic class statistics from unlabeled target streams \cite{fuchs2025online,dai2025free,han2026dota,zhang2026backpropagation}. However, these methods mainly operate on image- or instance-level observations with relatively coherent class evidence. In OVSS, class evidence is distributed across dense tokens with highly heterogeneous reliability, making direct distribution updates vulnerable to ambiguous boundaries and corrupted pseudo-labels. \emph{Our method instead estimates semantic-anchored residual distributions from verified region-supported tokens, enabling reliable dense TTA}.

%% file: sec/3_method.tex
\section{Method}

\begin{figure*}[tb]
    \centering
    \includegraphics[width=0.88\linewidth]{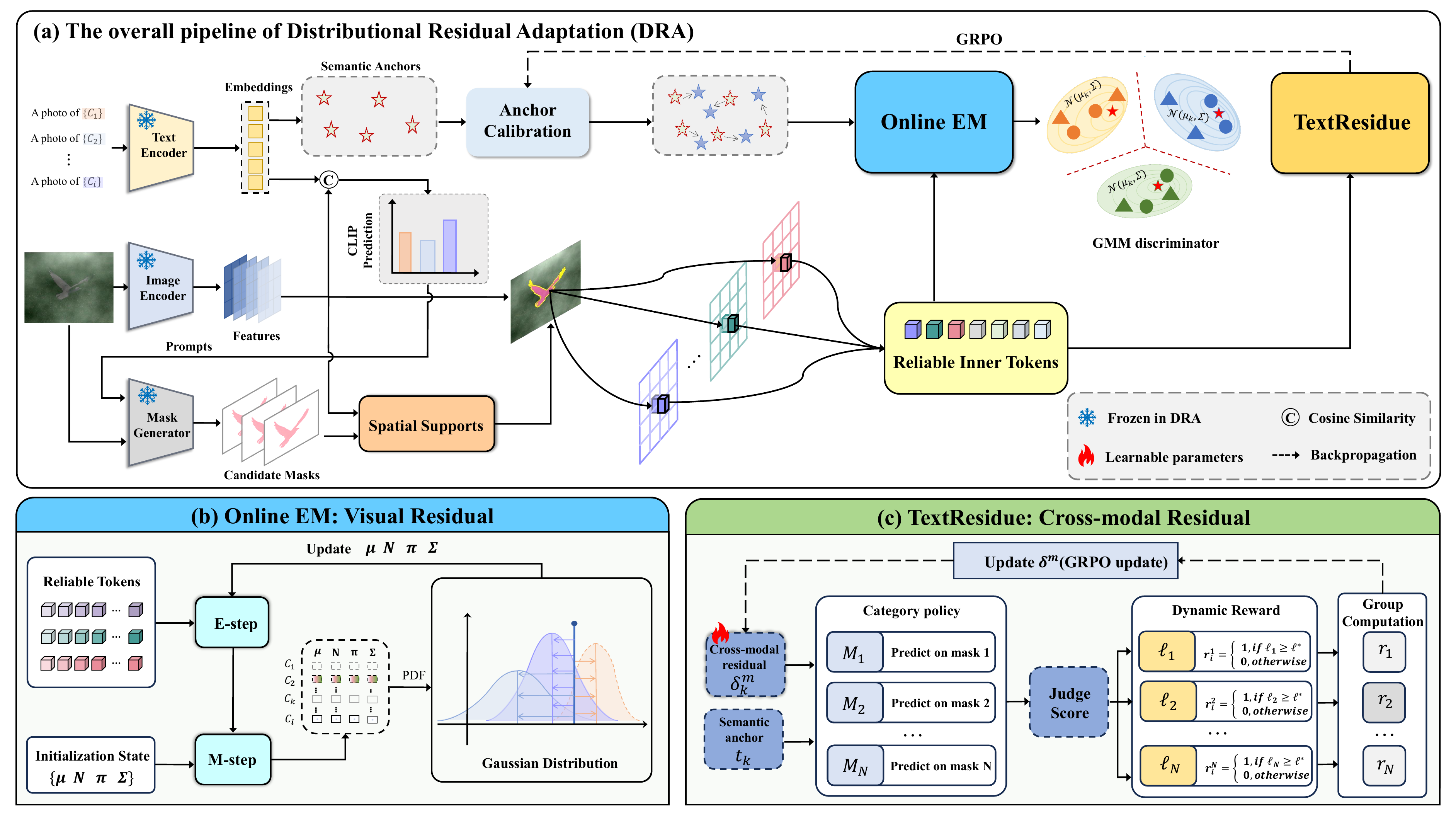}
    \vspace{-0.2cm}
\caption{
Overview of DRA. DRA verifies SAM masks as spatial supports and
retains reliable inner tokens for residual estimation. Online EM estimates
category-specific visual residuals through a local Gaussian mixture model, while
TextResidue calibrates the cross-modal residual with group-relative rewards from
verified regions. The resulting semantic-anchored Gaussian distributions are
used as discriminants for dense prediction, without introducing additional
encoder updates.}
    \label{fig:framework}
    \vspace{-0.2cm}
\end{figure*}

\subsection{Preliminary: Open-Vocabulary Prediction}
\label{sec:preliminary}

Let $\Phi_v$ and $\Phi_t$ denote the visual and textual encoders of a
vision-language model. For an input image $x$, the visual encoder extracts a set of dense
patch features $\mathbf{F}=\{\mathbf{f}_i\}_{i=1}^{N}$, where
$\mathbf{f}_i\in\mathbb{R}^{d}$ corresponds to the $i$-th spatial token. We use
$\mathbf{z}_i=\mathrm{Norm}(\mathbf{f}_i)$ to denote its normalized feature.
For each category $c_k$ in the open vocabulary
$\mathcal{C}=\{c_k\}_{k=1}^{K}$, where $K$ is the number of candidate categories, the text encoder produces a textual prototype
\begin{equation}
    \mathbf{t}_k = \Phi_t(\mathrm{prompt}(c_k)),
\end{equation}
where prototypes obtained from multiple prompt templates are possibly averaged and subsequently normalized. Standard OVSS performs dense prediction through direct visual-textual matching as follows:
\begin{equation}
    s^{t}_{i,k}=\cos(\mathbf{z}_i,\mathbf{t}_k),
    \qquad
    p^{t}_{i,k}=
    \frac{\exp(s^{t}_{i,k}/\tau)}
    {\sum_{j=1}^{K}\exp(s^{t}_{i,j}/\tau)},
\end{equation}
where the superscript $t$ denotes matching against textual prototypes and $\tau$ is the temperature parameter. Under test-time corruptions, however, individual patch tokens may deviate substantially from their underlying category distributions while still yielding overconfident matching scores. DRA instead performs dense prediction by modeling the category-level distributions of reliable tokens around their corresponding text prototypes.

\subsection{Semantic-Anchored Residual Distribution}

Given a test image $x$ and an arbitrary vocabulary of textual categories
$\mathcal{C}=\{c_k\}_{k=1}^{K}$, our goal is to perform robust open-vocabulary semantic segmentation under test-time corruptions, without accessing source data or introducing additional updates to the VLM encoders. To this end, we propose \textbf{D}istributional \textbf{R}esidual \textbf{A}daptation (DRA), which preserves the semantic 
identity of each category through its frozen CLIP textual prototype $\mathbf{t}_k$, while estimating only lightweight residual shifts from the incoming test stream.
Specifically, DRA decomposes the target-domain shift into two complementary components:
a \emph{cross-modal residual} that calibrates the global language-to-vision alignment, and a \emph{category-specific visual residual} that characterizes class-wise deviations in the target visual domain.

\noindent\textbf{Cross-modal residual.}
Although CLIP aligns textual and visual representations within a shared embedding space, a systematic modality gap remains due to its contrastive pre-training objective \citep{liang2022mind}, which is further enlarged under test-time domain shifts and corruptions. We therefore introduce a lightweight text-side residual $\boldsymbol{\delta}_k^{m}$ (with $m$ denoting the cross-modal component of residual) to calibrate textual prototypes toward the target visual space:
\begin{equation}
    \tilde{\mathbf{t}}_k=\mathrm{Norm}\big(\mathbf{t}_k+\boldsymbol{\delta}^{m}_k\big),
    \label{eq:anchor}
\end{equation}
where $\boldsymbol{\delta}^{m}_k$ is initialized to the zero vector and updated only by the
reward-guided TextResidue module in Sec.~\ref{sec:textresidue}.
TextResidue maintains a category-specific text-side residual for each textual prototype. It is a category-coupled cross-modal residual while preserving the relative semantic geometry among textual prototypes.

\noindent\textbf{Visual residual.}
The category-coupled cross-modal residual corrects global modality misalignment but cannot capture category-dependent variations in the target visual domain. We thus associate each category with an additional visual residual:
\begin{equation}
    \mathbf{z}_i \mid y_i=k
    \;\sim\;
    \mathcal{N}\!\left(\tilde{\mathbf{t}}_k+\boldsymbol{\delta}^{v}_k,\;\boldsymbol{\Sigma}\right),
    \qquad
    \boldsymbol{\mu}_k \triangleq \tilde{\mathbf{t}}_k+\boldsymbol{\delta}^{v}_k,
    \label{eq:gen}
\end{equation}
where $\boldsymbol{\Sigma}$ is a shared diagonal covariance matrix. The category-specific residual $\boldsymbol{\delta}^{v}_k$ (with $v$ denoting the visual component of residual) describes how the visual distribution of category $k$ deviates from its calibrated textual anchor in the target domain, whereas the shared covariance models residual feature variations that are common across categories, including those induced by test-time corruptions.

\subsection{Reliable Sample Construction}
\label{sec:mask}

Estimating category-level residual distributions requires reliable
class-conditioned observations. In test-time OVSS, such observations are not
directly available: dense predictions can be noisy, and evidence for the same
category may appear in multiple disconnected regions. DRA therefore uses SAM \cite{kirillov2023segment}
masks only as candidate spatial supports, rather than dense pseudo-labels. Each
mask is first verified at the region level, and only reliable inner tokens from
accepted masks are retained for residual estimation.

Given the current dense posterior $p_{i,k}$, we extract the high-response region
of category $k$ as
\begin{equation}
    R_k=
    \left\{
    i \mid p_{i,k}>\tau_r\max_j p_{j,k}
    \right\},
\end{equation}
where $\tau_r\in(0,1)$ is the relative response threshold.                                                                                                           
The connected components of $R_k$ are converted into box prompts for SAM,
yielding a category-specific candidate mask set $\mathcal{M}_k$. For each
candidate mask $M\in\mathcal{M}_k$, we evaluate both its region-level reliability
and its alignment with the calibrated semantic anchor:
\begin{equation}
    Q(M,k)
    =
    \frac{1}{|M|}
    \sum_{i\in M}p_{i,k},
    \qquad
    U(M,k)
    =
    \frac{|M\cap R_k|}{|R_k|+\epsilon}.
\end{equation}
Here, $Q(M,k)$ measures category purity inside the mask, while $U(M,k)$ measures
how well the mask covers the high-response region. The geometric score is
\begin{equation}
    S_{\mathrm{geo}}(M,k)
    =
    Q(M,k)U(M,k)^{\eta}.
\end{equation}
With the mask-level feature
$\mathbf{m}=\mathrm{Norm}(|M|^{-1}\sum_{i\in M}\mathbf{z}_i)$, the semantic
consistency is
\begin{equation}
    S_{\mathrm{sem}}(M,k)
    =
    \max
    \left(
    0,\mathbf{m}^{\top}\widetilde{\mathbf{t}}_k
    \right).
\end{equation}
The final verification score is
\begin{equation}
    s(M,k)
    =
    \alpha_s S_{\mathrm{sem}}(M,k)
    +
    \beta_s S_{\mathrm{geo}}(M,k),
    \label{eq:score}
\end{equation}
where $\alpha_s,\beta_s\ge0$ weight semantic and geometric consistency,                                                                                              
respectively. We use $\alpha_s+\beta_s=1$.  
We retain only masks with sufficient verification scores:
\begin{equation}
    \mathcal{A}_k
    =
    \left\{
    M\in\mathcal{M}_k
    \mid
    s(M,k)>\tau_m
    \right\},
    \label{eq:accepted_masks}
\end{equation}
where $\tau_m$ is the mask acceptance threshold.
For each accepted mask $M\in\mathcal{A}_k$, DRA samples a compact set of reliable
inner tokens $\mathcal{Z}(M)$. The category-associated observations are then
collected as
\begin{equation}
    \mathcal{Z}_k
    =
    \bigcup_{M\in\mathcal{A}_k}
    \mathcal{Z}(M).
\end{equation}
The detailed token selection rule is provided in the Appendix. This design uses
mask-level verification to ensure spatial and semantic reliability, while
entropy-based token selection prevents residual estimation from being dominated
by uncertain boundaries or redundant neighboring features.

\subsection{Semantic-Anchored Online EM}
\label{sec:online_em}

DRA models the target-domain visual features with a local Gaussian mixture
model. Instead of storing historical tokens or introducing additional encoder updates, DRA maintains a compact set of online statistics, including class means
$\boldsymbol{\mu}=\{\boldsymbol{\mu}_k\}_{k=1}^{K}$, a shared covariance
$\boldsymbol{\Sigma}$, class priors $\boldsymbol{\pi}=\{\pi_k\}_{k=1}^{K}$, and soft counts
$\boldsymbol{N}=\{N_k\}_{k=1}^{K}$. Here, $N_k$ denotes the accumulated soft evidence assigned
to category $k$, which controls the online update of its Gaussian mean and
prior. These statistics are updated sequentially from reliable inner tokens
selected from accepted masks.

Specifically, DRA initializes the local GMM with the calibrated semantic anchors,
an identity shared covariance, a uniform class prior, and equal initial soft
counts:
\begin{equation}
    \boldsymbol{\mu}_k
    =
    \mathrm{Norm}(\widetilde{\mathbf{t}}_k),
    \qquad
    \boldsymbol{\Sigma}=\mathbf{I},
    \qquad
    \pi_k=\frac{1}{K},
    \qquad
    N_k=1 .
\end{equation}

\noindent Given the reliable inner tokens $\mathcal{Z}$ from an accepted mask $M$,
DRA updates the local GMM with an online EM procedure.

\paragraph{E-step.}
For each token $\mathbf{z}_j\in\mathcal{Z}$, DRA computes its posterior
responsibility for category $k$ under the current GMM:
\begin{equation}
    \gamma_{j,k}
    =
    \frac{
    \pi_k \mathcal{N}
    \left(
    \mathbf{z}_j
    \mid
    \boldsymbol{\mu}_k,
    \boldsymbol{\Sigma}
    \right)
    }{
    \sum_{k=1}^{K}
    \pi_k \mathcal{N}
    \left(
    \mathbf{z}_j
    \mid
    \boldsymbol{\mu}_k,
    \boldsymbol{\Sigma}
    \right)
    }.
\end{equation}
Here, $\gamma_{j,k}$ measures the soft assignment of token $\mathbf{z}_j$ to
category $k$. This avoids committing each token to a hard pseudo-label.

\paragraph{M-step.}
Using the posterior responsibilities, DRA updates the sufficient statistics of
the local GMM. The incoming soft count for category $k$ is
\begin{equation}
    \Delta N_k
    =
    \sum_{\mathbf{z}_j\in\mathcal{Z}}
    \gamma_{j,k}.
\end{equation}
The class mean and prior are then updated online:
\begin{equation}
    \boldsymbol{\mu}'_k
    =
    \mathrm{Norm}
    \left(
    \frac{
    N_k\boldsymbol{\mu}_k
    +
    \sum_{\mathbf{z}_j\in\mathcal{Z}}
    \gamma_{j,k}\mathbf{z}_j
    }{
    N_k+\Delta N_k+\epsilon
    }
    \right),
    N'_k=N_k+\Delta N_k,
\end{equation}
\begin{equation}
    \pi'_k
    =
    \frac{
    N'_k
    }{
    \sum_{k=1}^{K}N'_k+\epsilon
    } .
\end{equation}
The shared covariance is updated with a diagonal online estimator:
\begin{equation}
    \boldsymbol{\Sigma}'
    =
    \mathrm{OnlineCov}
    \left(
    \boldsymbol{\Sigma},
    \mathcal{Z},
    \{\Delta N_k\}_{k=1}^{K}
    \right),
\end{equation}
where the detailed covariance update is provided in the Appendix. After the update, we set $\boldsymbol{\mu}_k \leftarrow \boldsymbol{\mu}_k'$, $N_k \leftarrow N_k'$, $\pi_k \leftarrow \pi_k'$, and $\boldsymbol{\Sigma} \leftarrow \boldsymbol{\Sigma}'$.

After the online EM update, the local GMM naturally serves as a Gaussian
discriminant for dense prediction:
\begin{equation}
    \ell^{g}_k(\mathbf{z})
    =
    \log(\pi_k+\epsilon)
    -
    \frac{1}{2}
    (\mathbf{z}-\boldsymbol{\mu}_k)^{\top}
    \boldsymbol{\Sigma}^{-1}
    (\mathbf{z}-\boldsymbol{\mu}_k).
\end{equation}
During adaptation, the deviation between $\boldsymbol{\mu}_k$
and $\tilde{\mathbf{t}}_k$ represents the visual residual
(i.e., $\boldsymbol{\delta}_k^v$) of category $k$.
Before each online update, the current mean is softly reconciled with the latest
text anchor to prevent semantic drift, enabling the model to adapt the target-domain visual distribution.

\subsection{Group-Relative TextResidue Calibration}
\label{sec:textresidue}

The online EM update adapts visual residuals around the current semantic
anchors. However, the alignment between frozen CLIP text prototypes and
target-domain visual features may also exhibit a small systematic shift.
Directly optimizing text prompts from dense pseudo labels is unreliable in OVSS
due to noisy pseudo labels. We therefore design a lightweight TextResidue module
to calibrate textual anchors toward reliable target-domain evidence by updating
only the text-side residual with verifiable rewards.

\paragraph{Image-level regional group.}
DRA performs TextResidue calibration once after all accepted masks in the current
image have been processed. We collect all reliable inner-token observations into
a group
$\mathcal{G}=\{(\mathbf{z}_i,M_i,k_i)\}_{i=1}^{N_g}$, where
$\mathbf{z}_i\in\mathcal{Z}$ is an inner token from mask $M_i$, 
$k_i$ is the tentative category assigned to this mask, and $N_g$ denotes
the total number of inner-token items collected. Given the calibrated text
anchors $\widetilde{\mathbf{T}}
=\left\{
\widetilde{\mathbf{t}}_{k}
\right\}_{k=1}^{K}$, each token
defines a category policy
\begin{equation}
    \pi_{\theta}(k\mid \mathbf{z}_i)
    =
    \frac{
    \exp\left(\tau \mathbf{z}_i^{\top}\widetilde{\mathbf{t}}_{k}\right)
    }{
    \sum_{k=1}^{K}
    \exp\left(\tau \mathbf{z}_i^{\top}\widetilde{\mathbf{t}}_{k}\right)
    },
\end{equation}
where $\tau$ is a fixed temperature.

\paragraph{Reliability-aware reward.}
Since no target labels are available at test time, DRA builds rewards from
verifiable regional evidence. For each token $\mathbf{z}_i\in\mathcal{Z}$, we
first compute a mask-conditioned reliability score
\begin{equation}
    J_i
    = s(M_i)
    +
 C(\mathcal{Z})
    +
 C(\mathbf{z}_i).
\end{equation}
Here, $s(M_i)$ denotes the quality score of mask $M_i$,
$C(\mathcal{Z})$ denotes the aggregate confidence of the inner tokens in the
mask, and $C(\mathbf{z}_i)$ denotes the confidence of the current token. The
exact definitions of these confidence terms are provided in the Appendix.

To avoid using a fixed reward threshold across images with different evidence
quality, we follow a group-relative design~\cite{angheben2026specificity}. Specifically, the reliability score $J_i$ is first
discretized into a level $\ell_i\in\{0,\ldots,5\}$. The target level for the
current image is then determined by the best available evidence in the group:
\begin{equation}
    \ell^{\star}
    =
    \begin{cases}
    4, & \max_i \ell_i \ge 5,\\
    1, & \max_i \ell_i \le 0,\\
    \max_i \ell_i, & \text{otherwise}.
    \end{cases}
\end{equation}
The final reward is
\begin{equation}
r_i^* = \mathbf{1}[\ell_i \ge \ell^\star].
\end{equation}
This dynamic reward encourages TextResidue to follow the most reliable regional
evidence in the image, while avoiding over-updates from weak or ambiguous masks.

\paragraph{Group-relative optimization.}
Rewards are normalized within the group to obtain the advantage
\begin{equation}
    r_i
    =
    \frac{
    r_i^{*}-\mathrm{mean}(\{r_j^{*}\}_{j=1}^{N_g})
    }{
    \mathrm{std}(\{r_j^{*}\}_{j=1}^{N_g})+\epsilon
    } ,
\end{equation}
where $\epsilon$ is a small positive constant introduced for numerical
stability.
If the group contains too few items or has nearly zero reward variance, the
TextResidue update is skipped. Let $\pi_{\mathrm{old}}$ denote the policy before
the update. The probability ratio for the selected action $k_i$ is
\begin{equation}
    \rho_i
    =
    \frac{
    \pi_{\theta}(k_i\mid \mathbf{z}_i)
    }{
    \pi_{\mathrm{old}}(k_i\mid \mathbf{z}_i)
    } .
\end{equation}
We optimize the text residual with a clipped group-relative objective:
\begin{equation}
\begin{aligned}
    \mathcal{L}_{\mathrm{text}}
    =
    \frac{1}{N_g}\sum_{i=1}^{N_g}
    \Big[
    &-
    \min
    \big(
    \rho_i r_i,\,
    \mathrm{clip}(\rho_i,1-\epsilon,1+\epsilon)r_i
    \big)
    \\
    &+
    \beta_{\mathrm{KL}}
    D_{\mathrm{KL}}
    \big(
    \pi_{\theta}(\cdot\mid \mathbf{z}_i)
    \Vert
    \pi_{\mathrm{old}}(\cdot\mid \mathbf{z}_i)
    \big)
    \Big].
\end{aligned}
\end{equation}
The clipped ratio prevents a small set of masks from inducing large text-anchor
updates, while the KL term keeps the calibrated anchors close to the previous
text distribution.

%% file: sec/4_experiments.tex
\section{Experiments}

\subsection{Experimental Setup}

\noindent\textbf{Datasets and Evaluation Protocol.}
We conduct experiments on seven standard OVSS evaluation settings: Pascal VOC20 (V20), Pascal VOC21 (V21) \cite{everingham2010pascal}, Pascal Context59 (P59), Pascal Context60 (P60) \cite{mottaghi2014role}, Cityscapes \cite{cordts2016cityscapes}, COCO-Stuff (Stuff) \cite{caesar2018coco}, and COCO-Object (Object) \cite{lin2014microsoft}. Following MLMP, we further evaluate test-time robustness on V20, V21, P59, P60, and Cityscapes using 15 ImageNet-C-style corruptions at severity level 5. These corruptions cover noise, blur, weather and illumination variations, and digital distortions. Additional dataset details are provided in the Appendix. We use ``-O'' to denote the original clean setting and ``-C'' to denote the average over the 15 corruption types. The mean Intersection-over-Union (mIoU) is used as the evaluation metric for all experiments.

\noindent\textbf{Implementation Details.}
We use NACLIP with a CLIP ViT-L/14 backbone for OVSS and a frozen SAM ViT-B for mask generation. Both MLMP+SAM and DRA follow MLMP's visual LayerNorm adaptation protocol, with no additional encoder updates in DRA. Test images are processed sequentially, with the adaptation state reset for each dataset--corruption stream. Further implementation details are provided in the Appendix.

\begin{table}[t]
\centering
\caption{
Comparison on clean (\textit{O}) and corrupted (\textit{C}) OVSS benchmarks.
\textit{NoAdapt} denotes direct inference with NACLIP, while
\textit{NoAdapt+SAM} additionally incorporates SAM-based spatial support.
}
\vspace{-0.1cm}
\label{tab:sota_tta}

\scriptsize
\setlength{\tabcolsep}{1.5pt}
\renewcommand{\arraystretch}{1.12}

\resizebox{\columnwidth}{!}{%
\begin{tabular}{
@{}l
*{13}{c}
@{}
}
\toprule

\textbf{Benchmark}\rule{0pt}{13mm}
& \rotatebox[origin=l]{70}{\textbf{NoAdapt}}
& \rotatebox[origin=l]{70}{\textbf{NoAdapt+SAM}}
& \rotatebox[origin=l]{70}{\textbf{TENT}}
& \rotatebox[origin=l]{70}{\textbf{TPT}}
& \rotatebox[origin=l]{70}{\textbf{WATT}}
& \rotatebox[origin=l]{70}{\textbf{CLIPArTT}}
& \rotatebox[origin=l]{70}{\textbf{DPE}}
& \rotatebox[origin=l]{70}{\textbf{DPE+SAM}}
& \rotatebox[origin=l]{70}{\textbf{TDA}}
& \rotatebox[origin=l]{70}{\textbf{TDA+SAM}}
& \rotatebox[origin=l]{70}{\textbf{MLMP}}
& \rotatebox[origin=l]{70}{\textbf{MLMP+SAM}}
& \rotatebox[origin=l]{70}{\textbf{DRA (Ours)}} \\

\midrule

V20-O
& 75.91
& 77.18
& 77.00
& 75.39
& 57.73
& 72.77
& 76.54
& 78.46
& 76.41
& 79.86
& 83.76
& \underline{85.32}
& \textbf{86.38}\upmark{1.06} \\

\rowcolor{gray!14}
V20-C
& 69.01
& 70.10
& 69.03
& 69.03
& 48.30
& 63.39
& 69.88
& 71.91
& 69.69
& 71.91
& 77.58
& \underline{78.86}
& \textbf{79.47}\upmark{0.61} \\

\addlinespace[1pt]

V21-O
& 45.12
& 45.84
& 45.65
& 45.17
& 28.58
& 39.50
& 46.03
& 46.89
& 45.53
& 46.61
& 50.78
& \underline{51.60}
& \textbf{58.84}\upmark{7.24} \\

\rowcolor{gray!14}
V21-C
& 40.75
& 41.16
& 40.95
& 40.77
& 24.12
& 34.16
& 41.90
& 42.32
& 41.40
& 42.02
& 46.25
& \underline{46.72}
& \textbf{50.31}\upmark{3.59} \\

\addlinespace[1pt]

P59-O
& 28.23
& 29.18
& 28.73
& 28.26
& 16.55
& 24.60
& 28.73
& 29.22
& 28.35
& 29.20
& 31.95
& \underline{32.39}
& \textbf{36.66}\upmark{4.27} \\

\rowcolor{gray!14}
P59-C
& 23.88
& 24.47
& 23.88
& 23.88
& 13.37
& 19.72
& 24.37
& 24.72
& 24.20
& 24.83
& 27.03
& \underline{27.26}
& \textbf{29.26}\upmark{2.00} \\

\addlinespace[1pt]

P60-O
& 24.95
& 25.68
& 25.29
& 24.98
& 14.77
& 21.88
& 25.38
& 25.76
& 25.11
& 25.80
& 27.99
& \underline{28.36}
& \textbf{32.17}\upmark{3.81} \\

\rowcolor{gray!14}
P60-C
& 21.39
& 21.83
& 21.25
& 21.49
& 12.08
& 17.79
& 21.76
& 22.03
& 21.65
& 22.14
& 24.07
& \underline{24.26}
& \textbf{26.08}\upmark{1.82} \\

\addlinespace[1pt]

City-O
& 29.49
& 31.56
& 30.95
& 29.57
& 20.77
& --
& 31.00
& 31.07
& 29.40
& 29.95
& 33.35
& \underline{35.49}
& \textbf{41.23}\upmark{5.74} \\

\rowcolor{gray!14}
City-C
& 21.63
& 22.49
& 21.64
& 21.60
& 13.45
& --
& 22.80
& 23.05
& 20.30
& 22.26
& 23.02
& \underline{24.10}
& \textbf{26.65}\upmark{2.55} \\

\addlinespace[1pt]

Object-O
& 23.80
& 24.21
& 24.88
& 23.84
& 14.14
& 21.34
& 24.16
& 24.76
& 23.68
& 24.56
& 28.84
& \underline{29.60}
& \textbf{33.73}\upmark{4.13} \\

Stuff-O
& 18.34
& 18.81
& 18.76
& 18.35
& 9.49
& 15.48
& 18.66
& 19.03
& 18.53
& 19.14
& 21.25
& \underline{21.82}
& \textbf{24.49}\upmark{2.67} \\

\midrule

\textbf{Avg.}
& 35.21
& 36.04
& 35.67
& 35.19
& 22.78
& --
& 35.93
& 36.60
& 35.35
& 36.52
& 39.66
& \underline{40.48}
& \textbf{43.77}\upmark{3.29} \\

\bottomrule
\end{tabular}%
}
\end{table}

\begin{table}[t]
\centering
\caption{
Compatibility analysis of the proposed method with existing training-free OVSS methods.
}
\vspace{-0.1cm}
\label{tab:train_free_ovss}
\tiny

\resizebox{\columnwidth}{!}{%
\begin{tabular}{@{}lcccccccc@{}}
\toprule
\multirow{2}{*}{\textbf{Dataset}}
& \multicolumn{3}{c}{\textbf{ProxyCLIP}}
& \multicolumn{3}{c}{\textbf{ResCLIP}}
& \multicolumn{2}{c}{\textbf{CorrCLIP}} \\
\cmidrule(lr){2-4}
\cmidrule(lr){5-7}
\cmidrule(lr){8-9}

& \textbf{Base}
& \textbf{+SAM}
& \textbf{+DRA}
& \textbf{Base}
& \textbf{+SAM}
& \textbf{+DRA}
& \textbf{Base}
& \textbf{+DRA} \\
\midrule

V21-C
& 52.57
& 52.06
& \textbf{53.30}\upmark{1.24}
& 46.63
& 46.43
& \textbf{47.63}\upmark{1.20}
& 65.39
& \textbf{66.41}\upmark{1.02} \\

V20-C
& 74.11
& 75.35
& \textbf{77.22}\upmark{1.87}
& 74.73
& 75.31
& \textbf{76.36}\upmark{1.05}
& 80.32
& \textbf{81.05}\upmark{0.73} \\

P59-C
& 30.36
& 30.21
& \textbf{31.38}\upmark{1.17}
& 25.94
& 26.04
& \textbf{28.81}\upmark{2.77}
& 39.47
& \textbf{40.46}\upmark{0.99} \\

P60-C
& 28.08
& 27.88
& \textbf{28.83}\upmark{0.95}
& 23.64
& 23.54
& \textbf{26.14}\upmark{2.60}
& 34.12
& \textbf{35.10}\upmark{0.98} \\

City-C
& 29.96
& 29.42
& \textbf{30.94}\upmark{1.52}
& 24.25
& 24.97
& \textbf{29.25}\upmark{4.28}
& 37.04
& \textbf{40.61}\upmark{3.57} \\

\midrule

\textbf{Avg.}
& 43.02
& 42.98
& \textbf{44.33}\upmark{1.35}
& 39.04
& 39.26
& \textbf{41.64}\upmark{2.38}
& 51.27
& \textbf{52.73}\upmark{1.46} \\

\bottomrule
\end{tabular}%
}
\vspace{-0.3cm}
\end{table}

\subsection{Comparison with State-of-the-Art Methods}

\noindent\textbf{Quantitative results.}
We compare DRA with several strong test-time adaptation (TTA) methods, including TENT \cite{wang2021tent}, TPT \cite{shu2022test}, WATT \cite{osowiechi2024watt}, CLIPArTT \cite{a2025clipartt}, and MLMP \cite{noori2026test}, as well as knowledge-accumulation methods DPE \cite{zhang2024dual} and TDA \cite{karmanov2024efficient}. As shown in Table \ref{tab:sota_tta}, DRA achieves the best performance across all clean and corrupted settings, outperforming the strongest baseline MLMP+SAM by 3.29\% in terms of average mIoU. The gains are particularly pronounced on V21-O, City-O, P59-O, and P60-O, reaching 7.24\%, 5.74\%, 4.27\%, and 3.81\% improvements, respectively. DRA also maintains consistent improvements under corruptions, with improvements of 3.59\% on V21-C, 2.55\% on City-C, 2.0\% on P59-C, and 1.82\% on P60-C. Its consistent advantage over all SAM-assisted baselines, including DPE+SAM, TDA+SAM, and MLMP+SAM, shows that the improvements cannot be attributed solely to mask-based spatial support. Instead, these results validate the proposed semantic-anchored distribution modeling, in which reliable inner tokens enable class-conditional visual adaptation, while TextResidue further calibrates cross-modal alignment.

\noindent\textbf{Compatibility with training-free OVSS methods.}
To assess the generality of DRA, we integrate it with three representative training-free OVSS methods: ProxyCLIP \cite{lan2024proxyclip}, ResCLIP \cite{yang2025resclip}, and CorrCLIP \cite{zhang2025corrclip}. As shown in Table \ref{tab:train_free_ovss}, across the five corrupted benchmarks, DRA improves the SAM-assisted ProxyCLIP and ResCLIP variants by an average of 1.35\% and 2.38\% in mIoU, respectively, while yielding an average gain of 1.46\% over the CorrCLIP baseline. These results show that DRA complements diverse dense feature extraction and spatial reasoning mechanisms, confirming that its effectiveness is not tied to a specific OVSS backbone.

\begin{figure}[t]
    \centering
    \includegraphics[width=0.94\columnwidth]{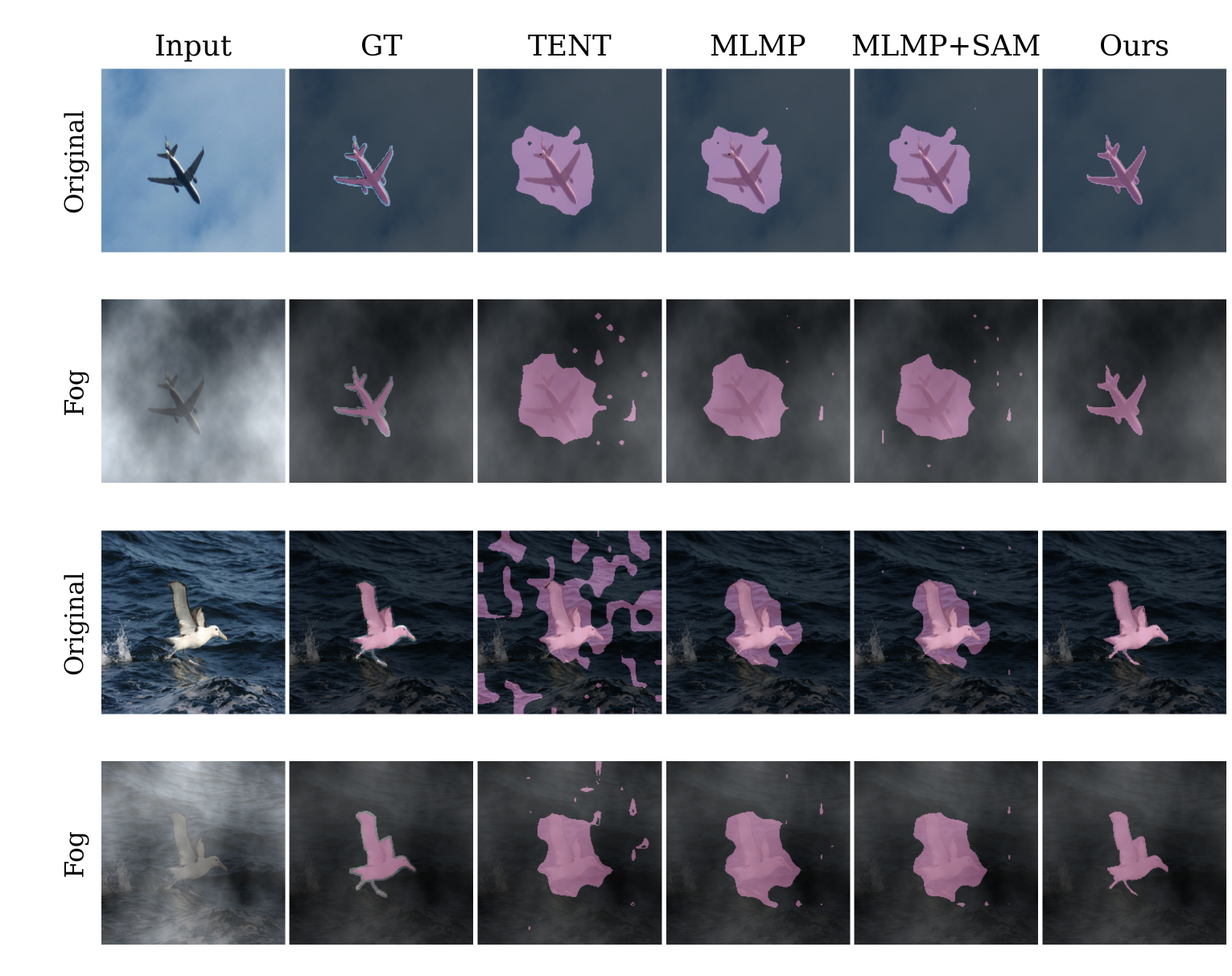}
    \vspace{-0.2cm}
    \caption{
    Qualitative comparison of DRA, TENT, MLMP, and MLMP+SAM under clean and fog scenarios on the V21 dataset.
    }
    \label{fig:qualitative_results}
\end{figure}

\noindent\textbf{Qualitative results.}
Figure \ref{fig:qualitative_results} compares DRA with TENT and MLMP in clean and fog-corrupted scenarios. DRA produces more complete and spatially coherent segmentation maps, preserving object boundaries while reducing fragmented predictions and inter-class confusion. These improvements are particularly evident under severe corruption, where TENT and MLMP often generate scattered responses or misclassify corrupted regions. In contrast, DRA more reliably recovers the full extent of target objects, supporting the effectiveness of semantic-anchored residual distribution modeling in stabilizing category-level predictions under test-time shifts. More qualitative results are provided in the Appendix.

\subsection{Ablation Study}

\begin{table}[t]
\centering
\caption{Component-wise ablation of DRA.}
\vspace{-0.1cm}
\label{tab:component_ablation}

\scriptsize
\setlength{\tabcolsep}{1.8pt}
\renewcommand{\arraystretch}{1.10}

\resizebox{\columnwidth}{!}{%
\begin{tabular}{@{}lcccccccc@{}}
\toprule

\multirow{2}{*}{\textbf{Configuration}}
& \multicolumn{2}{c}{\textbf{Components}}
& \multicolumn{6}{c}{\textbf{mIoU (\%)}} \\

\cmidrule(lr){2-3}
\cmidrule(lr){4-9}

& \textbf{Online EM}
& \textbf{TextResidue}
& \textbf{V21-O}
& \textbf{V21-C}
& \textbf{P59-O}
& \textbf{P59-C}
& \textbf{Object-O}
& \textbf{Avg.} \\

\midrule

Baseline (MLMP)
&
&
& 50.78
& 46.25
& 31.95
& 27.03
& 28.84
& 36.97 \\

MLMP+SAM
&
&
& 51.60
& 46.72
& 32.39
& 27.26
& 29.60
& 37.51 \\

Online EM only
& \cmark
&
& 57.56
& 49.57
& 35.47
& 28.44
& 31.65
& 40.54 \\

TextResidue only
&
& \cmark
& 53.12
& 47.37
& 33.30
& 27.68
& 30.38
& 38.37 \\

\rowcolor{gray!12}
\textbf{Full DRA}
& \cmark
& \cmark
& \textbf{58.84}
& \textbf{50.31}
& \textbf{36.66}
& \textbf{29.26}
& \textbf{33.73}
& \textbf{41.76} \\

\bottomrule
\end{tabular}%
}
\vspace{-0.3cm}
\end{table}

\noindent\textbf{Component ablation.}
We conduct component-wise ablation studies on V21 and P59 benchmarks under both clean and corrupted settings, as well as on the COCO-Object dataset, to assess the contributions of Online EM and TextResidue. As shown in Table \ref{tab:component_ablation}, MLMP and MLMP+SAM achieve 36.97\% and 37.51\% average mIoU. Compared with MLMP+SAM, adding Online EM alone improves all five settings to 40.54\% (+3.03\%). The largest improvements occur on V21-O and P59-O, with gains of 5.96\% and 3.08\%, respectively, confirming the effectiveness of estimating class-conditional target distributions from reliable inner-token observations. TextResidue alone also raises the average mIoU by 0.86\% to 38.37\%, demonstrating the benefit of calibrating textual anchors toward visual evidence in the target domain. Combining both components achieves the best performance in every setting, reaching 41.76\% mIoU on average and outperforming MLMP+SAM by 4.25\%. These results confirm the complementary roles of the two components: Online EM captures category-specific visual distribution shifts, while TextResidue reduces cross-modal misalignment by calibrating the corresponding semantic anchors.

\begin{figure}[t]
    \centering
    \includegraphics[
        width=0.86\columnwidth,
        keepaspectratio
    ]{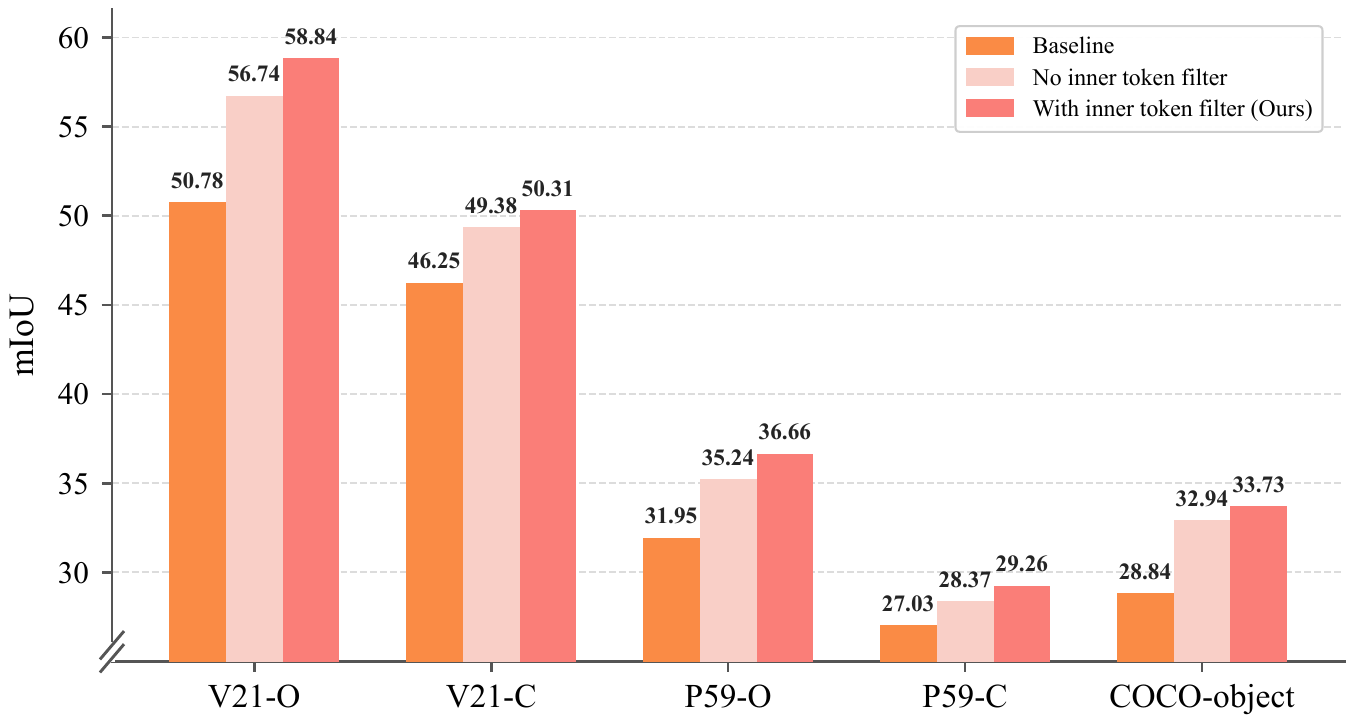}
    \vspace{-0.2cm}
    \caption{
    Ablation study of inner-token filtering across five evaluation settings.
    }
    \label{fig:mask_ablation}
\end{figure}

\noindent\textbf{Effect of inner-token filtering.} As shown in Fig. \ref{fig:mask_ablation}, using all non-empty SAM masks and their full-mask tokens improves performance across all five settings, while inner-token filtering brings consistent further gains. For example, on V21-O, mIoU increases from 56.74\% to 58.84\%, a gain of 2.1\%; on V21-C, it also improves from 49.38\% to 50.31\%, yielding a 0.93\% gain under corruptions. This suggests that raw masks may contain ambiguous boundaries and unstable tokens that distort class-conditional estimation. By retaining only reliable inner tokens, DRA obtains cleaner regional observations and more reliable class-conditional statistics, thereby stabilizing online EM updates and reducing semantic drift.

\noindent\textbf{Inference efficiency analysis.}
As shown in Table \ref{tab:efficiency_comparison}, our method achieves the highest segmentation accuracy of 50.31\% mIoU with an inference time of 1.08 seconds per image. Compared with MLMP+SAM, DRA only introduces 0.02 seconds and 187.39 GFLOPS per image of additional computation, while reducing GPU memory consumption by 900 MiB and improving mIoU by 3.59\%. These results demonstrate that DRA provides a favorable trade-off between adaptation efficiency and segmentation accuracy.

\noindent\textbf{Additional experiments.} Hyperparameter sensitivity analysis, experiments on additional model architectures, and further experimental results are provided in the Appendix.

\begin{table}[t]
\centering
\caption{
Comparison of inference efficiency and accuracy.
}
\vspace{-0.1cm}
\label{tab:efficiency_comparison}

\scriptsize
\setlength{\tabcolsep}{3.2pt}
\renewcommand{\arraystretch}{1.10}

\resizebox{\columnwidth}{!}{%
\begin{tabular}{@{}lccccc@{}}
\toprule

\textbf{Methods}
& \textbf{SAM}
& \textbf{Time (sec/img)} $\downarrow$
& \textbf{GFLOPs} $\downarrow$
& \textbf{Memory (MiB)} $\downarrow$
& \textbf{mIoU (\%)} $\uparrow$ \\

\midrule

MLMP+SAM
& \cmark
& 1.06
& 4717.10
& 4652
& 46.72 \\

TDA+SAM
& \cmark
& 1.18
& 6901.97
& 8594
& 42.02 \\

\rowcolor{gray!12}
DRA (Ours)
& \cmark
& 1.08
& 4904.49
& 3752
& 50.31 \\

\bottomrule
\end{tabular}%
}
\vspace{-0.2cm}
\end{table}

%% file: sec/5_Discussion.tex

%% file: sec/6_conclusion.tex
\section{Conclusion}
We proposed Distributional Residual Adaptation (DRA), a test-time adaptation framework for robust OVSS. DRA models target-domain features as semantic-anchored class-conditional distributions, decomposing domain shifts into a cross-modal residual for text-anchor calibration and category-specific visual residuals for intra-class variation. Using verified promptable masks as spatial supports, DRA selects reliable inner tokens and updates compact class statistics via online EM. A group-relative TextResidue objective further enables conservative text-side calibration from regional evidence. Experiments on clean and corrupted benchmarks demonstrate the effectiveness and generality of DRA under test-time shifts. 

\section*{Acknowledgments}
The contribution of J. Yin was supported by the National Natural Science Foundation of China (No. 62406037) and the Fundamental Research Funds for the Central Universities (No. FRF-TP-26-103).
The contribution of J. Yang was supported by the National Natural Science Foundation of China (No. 62322607, 62236010 and 62276261), and the Beijing Natural Science Foundation (No. L252033).

%% file: sec/7_appendix.tex
\section{Method Details}

\subsection{Details of Reliable Inner-Token Selection}
\label{app:inner_token_selection}

For each accepted mask $M$, DRA constructs a compact observation set
$\mathcal{Z}(M)$ from the visual tokens covered by the mask. Let
$\Omega(M)$ denote the corresponding locations on the token grid. Given the
posterior distribution $\mathbf{p}_i=\{p_{i,k}\}_{k=1}^{K}$, the predictive
entropy of token $\mathbf{z}_i$ is defined as
\begin{equation}
    H(\mathbf{p}_i)
    =
    -\sum_{k=1}^{K}
    p_{i,k}\log\left(p_{i,k}+\epsilon\right),
\end{equation}
where $\epsilon$ is a small positive constant for numerical stability.

We first remove unstable tokens whose entropy exceeds a predefined threshold:
\begin{equation}
    \mathcal{Z}^{0}(M)
    =
    \left\{
    \mathbf{z}_i
    \mid
    i\in\Omega(M),\;
    H(\mathbf{p}_i)<\tau_h
    \right\},
    \label{eq:entropy_filter}
\end{equation}
where $\tau_h$ controls the reliability requirement for token admission.

Let
$\mathcal{Z}^{0}(M)=\{\mathbf{z}_{i_l}\}_{l=1}^{L_M}$ denote the retained
tokens arranged in ascending order of predictive entropy:
\begin{equation}
    H(\mathbf{p}_{i_1})
    \leq
    H(\mathbf{p}_{i_2})
    \leq
    \cdots
    \leq
    H(\mathbf{p}_{i_{L_M}}),
\end{equation}
where $L_M=|\mathcal{Z}^{0}(M)|$. To bound the contribution of each mask, we
define the sampling stride as
\begin{equation}
    \Delta_M
    =
    \max
    \left(
    1,
    \left\lceil
    \frac{L_M}{N_{\max}}
    \right\rceil
    \right),
\end{equation}
where $N_{\max}$ is the maximum number of observations retained from a single
mask. The final inner-token set is
\begin{equation}
    \mathcal{Z}(M)
    =
    \left\{
    \mathbf{z}_{i_{1+q\Delta_M}}
    \;\middle|\;
    q=0,\ldots,Q_M-1
    \right\},
    \label{eq:inner_token_sampling}
\end{equation}
with
\begin{equation}
    Q_M
    =
    \min
    \left(
    N_{\max},
    1+
    \left\lfloor
    \frac{L_M-1}{\Delta_M}
    \right\rfloor
    \right).
\end{equation}
If no token satisfies the entropy criterion, we set
$\mathcal{Z}(M)=\varnothing$ and exclude the mask from subsequent updates.

This procedure prioritizes reliable low-entropy tokens while preventing large
masks from dominating the online statistics. Sampling at regular intervals
along the entropy-ordered sequence further avoids concentrating the observation
set on tokens with nearly identical confidence, yielding a compact and
representative set for residual estimation.

\subsection{Details of the Shared Covariance Update}
\label{app:online_cov}

The operator $\mathrm{OnlineCov}$ in Sec. 3.4 in the main paper updates the
shared diagonal covariance using the posterior responsibilities and class means
obtained in the current EM iteration. These quantities are omitted from the
operator arguments in the main paper for notational simplicity.

Let
\begin{equation}
    \mathbf{v}
    =
    \operatorname{diag}(\boldsymbol{\Sigma})
    \in\mathbb{R}^{d}
\end{equation}
denote the diagonal variance vector of the current covariance matrix. For the
reliable token set $\mathcal{Z}$ associated with an accepted mask, the total
incoming soft count is
\begin{equation}
    \Delta N
    =
    \sum_{k=1}^{K}\Delta N_k
    =
    \sum_{\mathbf{z}_j\in\mathcal{Z}}
    \sum_{k=1}^{K}\gamma_{j,k}.
\end{equation}
Using the posterior responsibilities from the E-step and the updated class
means $\{\boldsymbol{\mu}'_k\}_{k=1}^{K}$, we estimate the diagonal residual
variance of the current observation set as
\begin{equation}
    \widehat{\mathbf{v}}_{\mathcal{Z}}
    =
    \frac{
    \displaystyle
    \sum_{\mathbf{z}_j\in\mathcal{Z}}
    \sum_{k=1}^{K}
    \gamma_{j,k}
    \left(
    \mathbf{z}_j-\boldsymbol{\mu}'_k
    \right)^{\odot 2}
    }{
    \Delta N+\epsilon
    },
    \label{eq:batch_covariance}
\end{equation}
where $(\cdot)^{\odot 2}$ denotes element-wise squaring. The estimated variance
is clipped element-wise to avoid degenerate or excessively large values:
\begin{equation}
    \widehat{\mathbf{v}}_{\mathcal{Z}}
    \leftarrow
    \operatorname{clip}
    \left(
    \widehat{\mathbf{v}}_{\mathcal{Z}},
    v_{\min},
    v_{\max}
    \right),
\end{equation}
where $v_{\min}>0$ ensures that the covariance remains invertible, while
$v_{\max}$ limits the influence of severely corrupted observations.

We then combine the incoming estimate with the accumulated covariance using a
count-adaptive interpolation weight:
\begin{equation}
    \alpha_{\mathcal{Z}}
    =
    \frac{
    \Delta N
    }{
    \sum_{k=1}^{K}N_k+\Delta N+\epsilon
    }.
    \label{eq:covariance_weight}
\end{equation}
The variance vector is updated as
\begin{equation}
    \mathbf{v}'
    =
    \operatorname{clip}
    \left(
    (1-\alpha_{\mathcal{Z}})\mathbf{v}
    +
    \alpha_{\mathcal{Z}}
    \widehat{\mathbf{v}}_{\mathcal{Z}},
    v_{\min},
    v_{\max}
    \right),
    \label{eq:online_covariance_update}
\end{equation}
and the resulting shared covariance is
\begin{equation}
    \boldsymbol{\Sigma}'
    =
    \operatorname{Diag}(\mathbf{v}').
\end{equation}

The count-adaptive weight assigns a larger contribution to observation sets
with greater effective mass, while preserving previously accumulated statistics
when only a few reliable tokens are available. If $\mathcal{Z}$ is empty or
$\Delta N$ is numerically negligible, the covariance update is skipped. Since
DRA maintains only the diagonal variance vector and online soft counts, this
update does not require storing historical token features.

\section{Dataset Details}

As summarized in Table \ref{tab:datasets}, we evaluate DRA on seven standard OVSS benchmarks with complementary label protocols and scene characteristics. Pascal VOC \cite{everingham2010pascal} is evaluated under two settings: V20 contains 20 foreground object categories, whereas V21 additionally treats background as an explicit category. Pascal Context \cite{mottaghi2014role} provides dense annotations for more than 400 semantic categories, from which we adopt the commonly used subset of 59 frequent classes; P59 excludes background, while P60 includes it as an additional category. Cityscapes \cite{cordts2016cityscapes} contains approximately 5,000 finely annotated urban street images collected from 50 cities and exhibits substantial variations in illumination, scene layout, background, and dynamic objects. COCO-Object \cite{lin2014microsoft} evaluates 80 foreground object categories, whereas COCO-Stuff \cite{caesar2018coco} further includes 91 stuff categories, resulting in a total of 171 semantic classes.

\begin{table}[h]
\centering
\caption{Dataset and evaluation settings. All datasets are evaluated on their original clean test sets; Pascal VOC20/21, Pascal Context59/60, and Cityscapes are additionally evaluated under 15 synthetic corruptions.
}
\label{tab:datasets}
\small
\begin{tabular}{lll}
\toprule
Dataset            & Class protocol             & Test setting \\
\midrule
Pascal VOC20       & 20 Objects                 & O + C15 \\
Pascal VOC21       & 20 Objects + Background    & O + C15 \\
Pascal Context59   & 59 Objects                 & O + C15 \\
Pascal Context60   & 59 Objects + Background    & O + C15 \\
Cityscapes         & Urban                      & O + C15 \\
COCO-Stuff         & 80 Objects + 91 Stuff      & O \\
COCO-Object        & 80 Objects                 & O \\
\bottomrule
\end{tabular}
\end{table}

Following the protocol summarized in Table \ref{tab:datasets}, all seven datasets are evaluated on their original clean test sets. For V20, V21, P59, P60, and Cityscapes, we additionally construct corrupted test streams using 15 ImageNet-C-style perturbations at severity level 5, covering Gaussian, shot, and impulse noise; defocus, glass, motion, and zoom blur; snow, frost, and fog; brightness and contrast changes; elastic transformation, pixelation, and JPEG compression. COCO-Object and COCO-Stuff are evaluated only under their original settings. Each dataset–corruption pair is treated as an independent online test stream, and the accumulated distributional statistics and text residuals are reinitialized when switching to a new stream.

\begin{algorithm}[!t]
\caption{Distributional Residual Adaptation}
\label{alg:dra_compact}
\small
\begin{algorithmic}[1]

\REQUIRE Test stream $\mathcal{X}$, vocabulary $\mathcal{C}$,
VLM encoders $\Phi_v,\Phi_t$, and frozen SAM
\ENSURE Dense predictions $\{\hat{\mathbf{Y}}^{(n)}\}$

\STATE Encode category names to obtain text prototypes
$\{\mathbf{t}_k\}_{k=1}^{K}$

\STATE Initialize
$\boldsymbol{\delta}^{m}_k\gets\mathbf{0}$,
$\widetilde{\mathbf{t}}_k\gets\mathbf{t}_k$,
$\boldsymbol{\mu}_k\gets\widetilde{\mathbf{t}}_k$,
$\boldsymbol{\Sigma}\gets\mathbf{I}$,
$\pi_k\gets1/K$, and $N_k\gets1$

\FOR{each test image $x^{(n)}\in\mathcal{X}$}

    \STATE Extract normalized dense tokens
    $\{\mathbf{z}_i\}\gets
    \operatorname{Norm}(\Phi_v(x^{(n)}))$

    \STATE Compute Gaussian discriminant posteriors
    $\{p_{i,k}\}$ using
    $(\boldsymbol{\mu},\boldsymbol{\Sigma},\boldsymbol{\pi})$

    \STATE Produce the current dense prediction
    $\hat{\mathbf{Y}}^{(n)}
    \gets\{\arg\max_k p_{i,k}\}_i$

    \STATE Initialize regional group
    $\mathcal{G}\gets\varnothing$

    \FOR{$k=1$ to $K$}

        \STATE Extract high-response region
        \[
        R_k=
        \left\{
        i\mid
        p_{i,k}>\tau_r\max_j p_{j,k}
        \right\}
        \]

        \STATE Generate category-specific candidate masks
        $\mathcal{M}_k$ using SAM with box prompts

        \FOR{each $M\in\mathcal{M}_k$}

            \STATE Compute
            $S_{\mathrm{geo}}(M,k)$,
            $S_{\mathrm{sem}}(M,k)$, and
            \[
            s(M,k)=
            \alpha_sS_{\mathrm{sem}}(M,k)+
            \beta_sS_{\mathrm{geo}}(M,k)
            \]

            \IF{$s(M,k)>\tau_m$}

                \STATE Select reliable inner tokens
                $\mathcal{Z}(M)$ by entropy filtering
                and compact subsampling

                \STATE Update the regional group:
                \[
                \mathcal{G}\gets
                \mathcal{G}\cup
                \left\{
                (\mathbf{z}_i,M,k)
                \mid
                \mathbf{z}_i\in\mathcal{Z}(M)
                \right\}
                \]

            \ENDIF

        \ENDFOR

    \ENDFOR

    \IF{$\mathcal{G}\neq\varnothing$}

        \STATE Compute GMM responsibilities
        $\{\gamma_{i,k}\}$ for all admitted tokens

        \STATE Update online sufficient statistics
        $\{N_k,\pi_k,\boldsymbol{\mu}_k\}_{k=1}^{K}$
        and shared covariance $\boldsymbol{\Sigma}$

        \STATE Compute regional reliability rewards
        $\{r_i^*\}$ from mask quality and token confidence

        \STATE Normalize rewards within the current image
        to obtain group-relative advantages $\{r_i\}$

        \IF{the regional group is reliable}

            \STATE Optimize only text residuals
            $\{\boldsymbol{\delta}^{m}_k\}$
            with the clipped group-relative objective

            \STATE Update semantic anchors
            \[
            \widetilde{\mathbf{t}}_k
            \gets
            \operatorname{Norm}
            (\mathbf{t}_k+\boldsymbol{\delta}^{m}_k)
            \]
        \STATE Reconcile Gaussian means with the updated anchors:
        $\boldsymbol{\mu}_k\gets
        \operatorname{Norm}((1-\lambda_{\mathrm{rec}})
        \boldsymbol{\mu}_k+
        \lambda_{\mathrm{rec}}\widetilde{\mathbf{t}}_k)$
        \ENDIF

        \STATE Carry the updated text and Gaussian states
        to the next test image

    \ENDIF

\ENDFOR

\STATE \textbf{return}
$\{\hat{\mathbf{Y}}^{(n)}\}$

\end{algorithmic}
\end{algorithm}

\begin{table*}[t]
\centering
\caption{Detailed mIoU comparison of test-time adaptation methods on Pascal V21 using NACLIP as the OVSS backbone. Results are reported on the original test set and under 15 synthetic corruptions at severity level 5.}
\label{tab:detailed_results}

\scriptsize
\setlength{\tabcolsep}{5.2pt}
\renewcommand{\arraystretch}{1.05}

\resizebox{\textwidth}{!}{%
\begin{tabular}{@{}c l|*{12}{c}@{}}
\toprule


\multicolumn{2}{l|}{Dataset}
& No Adapt.
& TENT
& TPT
& WATT
& CLIPArTT
& DPE
& \shortstack{DPE\\+SAM}
& TDA
& \shortstack{TDA\\+SAM}
& MLMP
& \shortstack{MLMP\\+SAM}
& \textbf{DRA} \\
\midrule

& V21 (Original)
& 45.12
& 45.65
& 45.17
& 28.58
& 39.50
& 46.03
& 46.89
& 45.53
& 46.61
& 50.78
& \underline{51.60}
& \textbf{58.84} \\
\midrule

& Gaussian Noise
& 37.40
& 37.95
& 37.34
& 20.93
& 30.05
& 38.46
& 38.59
& 38.26
& 38.58
& 43.59
& \underline{43.67}
& \textbf{45.49} \\

& Shot Noise
& 39.33
& 39.17
& 39.23
& 22.06
& 32.07
& 40.61
& 40.71
& 39.99
& 40.27
& 45.55
& \underline{45.69}
& \textbf{47.60} \\

& Impulse Noise
& 37.81
& 37.73
& 37.78
& 19.95
& 30.52
& 38.89
& 39.20
& 38.70
& 39.14
& 43.89
& \underline{44.07}
& \textbf{46.15} \\

& Defocus Blur
& 41.46
& 41.46
& 41.46
& 24.79
& 34.27
& 42.43
& 42.63
& 41.87
& 42.32
& 46.00
& \underline{46.47}
& \textbf{50.30} \\

& Glass Blur
& 41.76
& 41.55
& 41.82
& 24.61
& 34.55
& 42.83
& 43.34
& 42.29
& 43.19
& 46.83
& \underline{47.36}
& \textbf{51.19} \\

& Motion Blur
& 42.65
& 42.81
& 42.74
& 25.66
& 36.07
& 43.71
& 44.02
& 43.28
& 43.76
& 47.72
& \underline{48.11}
& \textbf{51.47} \\

& Zoom Blur
& 34.46
& 34.25
& 34.44
& 20.74
& 28.44
& 35.45
& 35.95
& 34.92
& 35.54
& 39.07
& \underline{39.42}
& \textbf{41.45} \\

& Snow
& 40.13
& 40.47
& 40.23
& 25.02
& 33.98
& 41.62
& 42.09
& 40.88
& 41.43
& 46.30
& \underline{46.72}
& \textbf{50.32} \\

& Frost
& 40.70
& 41.83
& 40.80
& 23.43
& 34.09
& 41.71
& 42.54
& 41.18
& 42.13
& 46.78
& \underline{47.69}
& \textbf{52.97} \\

& Fog
& 42.50
& 42.67
& 42.47
& 24.95
& 36.37
& 43.92
& 44.29
& 43.02
& 44.07
& 47.61
& \underline{48.56}
& \textbf{54.03} \\

& Brightness
& 44.21
& 44.64
& 44.27
& 27.54
& 38.44
& 45.12
& 45.90
& 44.64
& 45.81
& 49.89
& \underline{50.68}
& \textbf{57.12} \\

& Contrast
& 40.44
& 40.14
& 40.44
& 23.89
& 33.68
& 41.99
& 42.13
& 41.36
& 41.77
& 45.22
& \underline{45.76}
& \textbf{49.21} \\

& Elastic Transform
& 40.63
& 41.78
& 40.67
& 24.40
& 35.38
& 41.89
& 43.19
& 41.30
& 43.10
& 46.87
& \underline{47.98}
& \textbf{53.77} \\

& Pixelate
& 44.70
& 44.95
& 44.79
& 27.74
& 38.14
& 45.77
& 45.70
& 45.37
& 45.21
& 50.11
& \underline{50.29}
& \textbf{53.01} \\

& JPEG Compression
& 43.05
& 42.87
& 43.05
& 26.04
& 36.29
& 44.24
& 44.51
& 43.89
& 44.09
& 48.27
& \underline{48.39}
& \textbf{50.59} \\

\rowcolor{gray!15}
& V21-C Average
& 40.75
& 40.95
& 40.77
& 24.12
& 34.16
& 41.90
& 42.32
& 41.40
& 42.02
& 46.25
& \underline{46.72}
& \textbf{50.31} \\

\bottomrule
\end{tabular}%
}
\end{table*}

\section{Implementation Details}
\label{app:implementation}

\noindent\textbf{Overall procedure.}
Algorithm~\ref{alg:dra_compact} summarizes the complete online inference and adaptation procedure of DRA, including reliable region construction, online distribution updates, and TextResidue calibration.

\noindent\textbf{Backbone and baseline adaptation.}
We use NACLIP~\cite{hajimiri2025pay} with a CLIP~\cite{radford2021learning} ViT-L/14 backbone as the default OVSS model. A frozen SAM ViT-B with the checkpoint \texttt{sam\_vit\_b\_01ec64.pth} is used to generate class-agnostic spatial masks. Following MLMP~\cite{noori2026test}, we adopt the same category names and seven prompt templates, and initialize each category anchor by averaging the corresponding text embeddings across templates. During testing, the text encoder, SAM, and all visual encoder parameters except LayerNorm remain frozen. For a fair comparison, both MLMP+SAM and DRA follow MLMP's visual LayerNorm adaptation protocol using Adam with a learning rate of $1\times10^{-3}$ for 10 optimization steps per image. DRA introduces no additional encoder updates.

\noindent\textbf{Mask generation and verification.}
For each category, we extract response regions using a relative threshold of $\tau_r=0.3$ with respect to the maximum category response. Connected regions containing fewer than 50 pixels are discarded before being converted into prompts for SAM. Candidate masks are evaluated using semantic and geometric scores weighted by $\alpha_s=0.4$ and $\beta_s=0.6$, respectively. Masks with a combined score below $\tau_m=0.1$ are discarded, followed by non-maximum suppression with an IoU threshold of $0.9$.


\noindent\textbf{Reliable inner-token selection.}
A token is considered reliable only if its predicted probability for the associated category exceeds $0.5$, its predictive entropy is lower than $\tau_h = 0.7\log K$, and its cosine similarity with the corresponding textual anchor is positive, where $K$  denotes the number of categories. Qualified tokens are sorted in ascending order of entropy and sampled with a stride of five. At most 256 tokens are retained from each accepted mask for online EM updates. These settings are shared across all datasets except Cityscapes, for which the sampling stride and the maximum number of tokens are adjusted to accommodate its different input resolution.

\noindent\textbf{Online distribution adaptation.}
The class means of the local GMM are initialized from the textual anchors, while the shared covariance is initialized as the identity matrix and the class priors are initialized uniformly. The adapted GMM logits and the base segmentation logits are combined through weighted fusion. The default fusion weights are $0.6$ and $0.4$ for the GMM and base branches, respectively, with dataset-specific adjustments when necessary. The conservative update coefficient for the visual residual is set to $1\times10^{-6}$.

\noindent\textbf{TextResidue optimization.}
TextResidue is optimized using AdamW with a learning rate of $1\times10^{-4}$ for three GRPO epochs per eligible test image. The probability-ratio clipping radius and KL regularization coefficient are set to $\epsilon=0.2$ and $\beta_{\mathrm{KL}}=0.01$, respectively. The policy temperature is set to $10$, and the gradient norm is clipped to $1$.

\noindent\textbf{Online evaluation protocol.}
Test images are processed sequentially with a batch size of one. All experiments are conducted online on a single NVIDIA GeForce RTX 3090 GPU without additional offline training or access to source-domain data. The adaptation state is maintained throughout each dataset--corruption stream and reinitialized at the beginning of each new stream.

\section{Additional Experiments}

\subsection{Detailed Performance Comparison}

Table \ref{tab:detailed_results} reports a detailed corruption-wise comparison on V21 using NACLIP as the common OVSS backbone. DRA achieves the highest mIoU on the original test set and under all 15 corruption types, demonstrating consistent robustness across noise, blur, weather, illumination, and digital distortions. On clean images, DRA improves the strongest baseline, MLMP+SAM, from 51.60\% to 58.84\% , yielding a gain of 7.24\%. Under corruption, it increases the average mIoU from 46.72\% to 50.31\%, corresponding to an improvement of 3.59\%. The gains are particularly substantial under brightness, elastic transformation, fog, and frost, where DRA outperforms MLMP+SAM by 6.44\%, 5.79\%, 5.47\%, and 5.28\%, respectively. DRA also maintains consistent improvements under severe noise and blur, including gains of 1.82\%, 1.91\%, and 2.08\% under Gaussian, shot, and impulse noise, and 3.83\% under both defocus and glass blur. Moreover, incorporating SAM into DPE, TDA, and MLMP improves their corrupted-set averages by only 0.42\%, 0.62\%, and 0.47\%, respectively. This contrast indicates that the performance gains of DRA cannot be attributed solely to mask-based spatial refinement, but instead arise from the complementary effects of verified regional observations, reliability-filtered token selection, semantic-anchored distribution estimation, and cross-modal residual calibration.


\subsection{Sensitivity to Test-Time Sample Order}

\begin{figure}[t]
    \centering
    \includegraphics[
        width=\linewidth,
        keepaspectratio
    ]{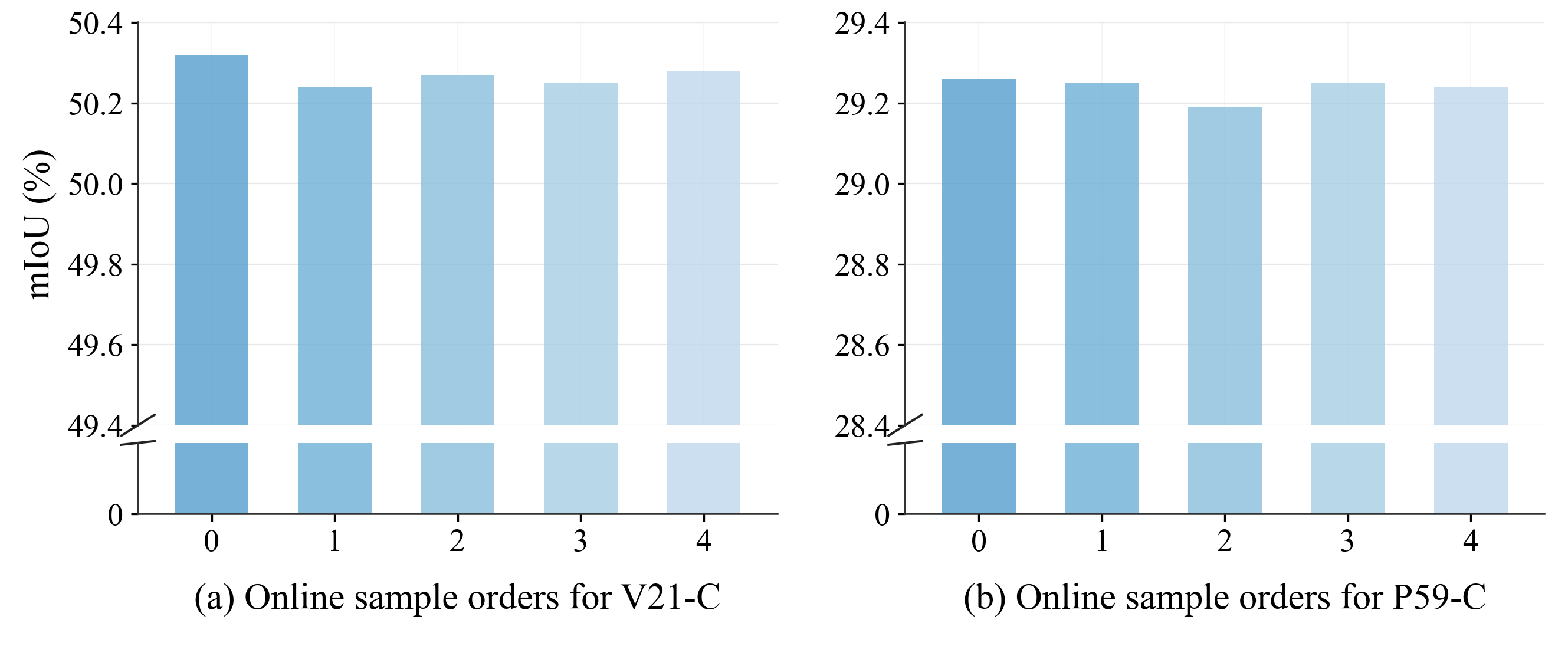}
    \caption{
    Sensitivity of DRA to test-time sample order. 
    }
    \label{fig:sample_order}
\end{figure}


Since DRA incrementally updates its category distributions and textual residuals from sequential test samples, its performance may depend on the order of sample arrival. To assess this potential sensitivity, we evaluate DRA on V21-C and P59-C using five randomly permuted test streams, indexed from 0 to 4 in Figure~\ref{fig:sample_order}. For each permutation, we reset the adaptation state at the start of each corruption stream and report the mIoU averaged over all 15 corruption types. As shown in Figure~\ref{fig:sample_order}, DRA exhibits only minor fluctuations across different sample orders. Although the arrival order affects the early composition of reliable regional observations, the proposed filtering strategy and conservative updates of visual distributions and textual residuals may mitigate error accumulation. These results indicate that our DRA is relatively insensitive to test-time sample ordering.

\subsection{Robustness across Foundation Segmentation Models}

\begin{table}[t]
\centering
\caption{Robustness evaluation of the proposed framework using different foundation segmentation models on corrupted datasets.}
\label{tab:foundation_model_robustness_c}

\small
\setlength{\tabcolsep}{7pt}
\renewcommand{\arraystretch}{1.15}

\begin{tabular}{@{}lcccc@{}}
\toprule
Dataset
& \shortstack{ DRA \\ \emph{w/} SAM}
& \shortstack{ DRA \\ \emph{w/} SAM 2}
& \shortstack{  SAM 3 \\ Only}
& \shortstack{ DRA \\ \emph{w/} SAM 3} \\
\midrule

V20-C
& 79.47
& 80.30
& 54.44
& \textbf{83.45} \\

V21-C
& 50.31
& 50.57
& 50.07
& \textbf{55.22} \\

P59-C
& 29.26
& 29.60
& 31.64
& \textbf{33.21} \\

P60-C
& 26.08
& 26.27
& 29.16
& \textbf{31.83} \\

City-C
& 26.65
& 26.88
& 30.72
& \textbf{32.15} \\

\bottomrule
\end{tabular}
\end{table}


Table~\ref{tab:foundation_model_robustness_c} evaluates DRA with three foundation segmentation models on five corrupted benchmarks. DRA maintains stable performance when replacing SAM \cite{kirillov2023segment} with SAM 2 \cite{ravi2025sam2}, while using SAM 3 \cite{carion2026sam} consistently leads to further improvements, indicating that DRA is compatible with different mask generators. In particular, compared with SAM 3 alone, DRA with SAM 3 achieves absolute mIoU gains of 29.01\%, 5.15\%, 1.57\%, 2.67\%, and 1.43\% on V20-C, V21-C, P59-C, P60-C, and City-C, respectively. These results suggest that DRA effectively complements foundation segmentation models by converting their spatial proposals into reliable class-conditional observations for robust test-time distribution adaptation.

\subsection{Robustness to SAM Mask Perturbations}


\begin{table}[t]
\centering
\caption{Robustness of DRA to Gaussian perturbations on SAM mask logits on V21. }
\label{tab:sam_perturbation}
\small
\setlength{\tabcolsep}{6pt}
\renewcommand{\arraystretch}{1.15}
\begin{tabular}{@{}lccc@{}}
\toprule
Setting & Without Perturbation & With Perturbation  \\
\midrule
Original       & 58.84 & 58.78 \\
\midrule
Gaussian Noise & 45.49 & 45.42 \\
Defocus Blur   & 50.30 & 50.16 \\
Snow           & 50.32 & 50.57 \\
Contrast       & 49.21 & 49.08 \\
\rowcolor{gray!15}
Corrupted Avg. & 48.83 & 48.81 \\
\bottomrule
\end{tabular}
\end{table}

To evaluate DRA's sensitivity to perturbations in SAM outputs, we add Gaussian noise to the pre-threshold SAM mask logits and evaluate performance on V21 under clean conditions and four corruption types (Gaussian noise, defocus blur, snow, and contrast). As shown in Table~\ref{tab:sam_perturbation}, the clean mIoU changes only slightly from 58.84\% to 58.78\%, while the average mIoU across the four corruption types decreases marginally from 48.83\% to 48.81\%. These results indicate that DRA is insensitive to moderate perturbations in SAM mask logits.

\subsection{Robustness with Lightweight SAM Variants}

\begin{table}[t]
\centering
\caption{Performance of our DRA with different lightweight SAM variants on V21 on clean images and four representative corruptions.}
\label{tab:lightweight_sam}
\scriptsize
\setlength{\tabcolsep}{3.5pt}
\renewcommand{\arraystretch}{1.15}
\resizebox{\columnwidth}{!}{%
\begin{tabular}{@{}lcccccc@{}}
\toprule
 \shortstack{Mask \\ Generator}
& Original
& \shortstack{Gaussian\\Noise}
& \shortstack{Defocus\\Blur}
& Snow
& Contrast
& \shortstack{Corrupted\\Avg.} \\
\midrule
SAM   & 58.84 & 45.49 & 50.30 & 50.32 & 49.21 & 48.83 \\
EfficientSAM & 58.35 & 46.22 & 50.49 & 51.10 & 49.56 & 49.34 \\
MobileSAM    & 58.40 & 45.70 & 49.90 & 50.20 & 48.61 & 48.60 \\
\bottomrule
\end{tabular}%
}
\end{table}

To examine DRA's dependence on high-capacity mask generators, we replace the default SAM (ViT-B) with EfficientSAM \cite{xiong2024efficientsam} and MobileSAM \cite{zhang2023faster}, keeping all other settings unchanged. As shown in Table~\ref{tab:lightweight_sam}, both variants achieve comparable performance on clean V21, with 58.35\% and 58.40\% mIoU, respectively, versus 58.84\% for SAM. Their average mIoU across four corruption types reaches 49.34\% and 48.60\%, respectively, compared with 48.83\% for SAM. These results demonstrate that DRA maintains consistent performance with lightweight mask generators.

\subsection{Performance on Small Objects}

\begin{table}[t]
\centering
\caption{Small-object segmentation results on 200 images from V21 dataset, where target objects occupy less than 15\% of the image area, under clean and four corrupted conditions.}
\label{tab:small_objects}
\small
\setlength{\tabcolsep}{7pt}
\renewcommand{\arraystretch}{1.15}
\begin{tabular}{@{}lccc@{}}
\toprule
Setting & MLMP+SAM & DRA (Ours) & Gain \\
\midrule
Original       & 33.62 & \textbf{43.52} & $+9.90$ \\
\midrule
Gaussian Noise & 26.01 & \textbf{29.37} & $+3.36$ \\
Defocus Blur   & 25.99 & \textbf{30.63} & $+4.64$ \\
Snow           & 28.41 & \textbf{34.89} & $+6.48$ \\
Contrast       & 26.69 & \textbf{32.49} & $+5.80$ \\
\rowcolor{gray!15}
Corrupted Avg. & 26.78 & \textbf{31.85} & $+5.07$ \\
\bottomrule
\end{tabular}
\end{table}

To evaluate the effectiveness of DRA on small objects, we randomly select 200 images from V21 containing objects that occupy less than $15\%$ of the whole image area. We compare DRA with MLMP+SAM under clean conditions and four representative corruptions. As shown in Table~\ref{tab:small_objects}, DRA improves mIoU from $33.62\%$ to $43.52\%$ on clean images and from $26.78\%$ to $31.85\%$ on average across the four corruptions. These results demonstrate that DRA consistently improves small-object segmentation under both clean and corrupted conditions, even when the spatial extent of the target objects is limited.

\subsection{Hyperparameter Analysis}

\begin{figure*}[!t]
    \centering
    \includegraphics[width=\textwidth]{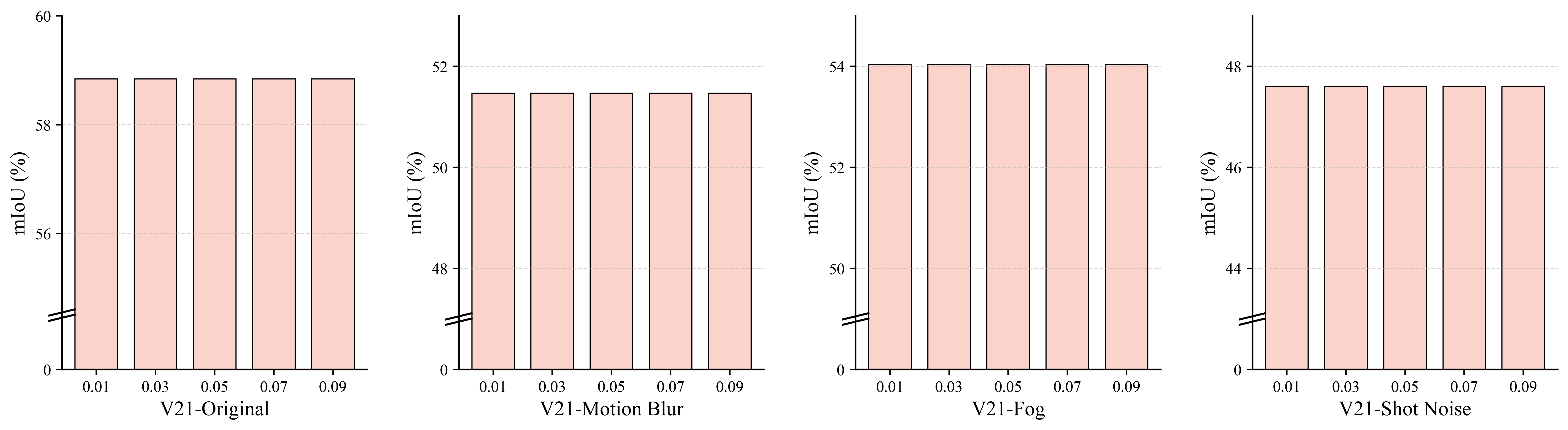}
    \caption{
        Sensitivity of DRA to the KL regularization coefficient $\beta_{KL}$ on V21 dataset.
    }
    \label{fig:kl_coefficient}
\end{figure*}

\begin{figure*}[!t]
    \centering
    \includegraphics[width=\textwidth]{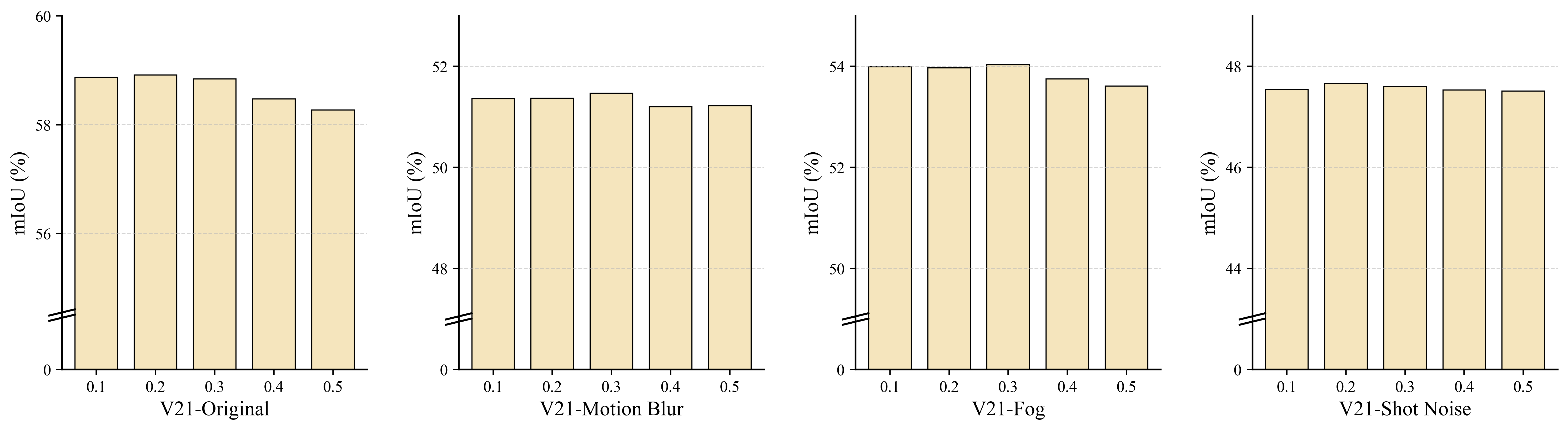}
    \caption{
        Sensitivity of DRA to the relative response threshold $\tau_{r}$ on V21 dataset.
    }
    \label{fig:response_threshold}
\end{figure*}

\begin{figure*}[!t]
    \centering
    \includegraphics[width=\textwidth]{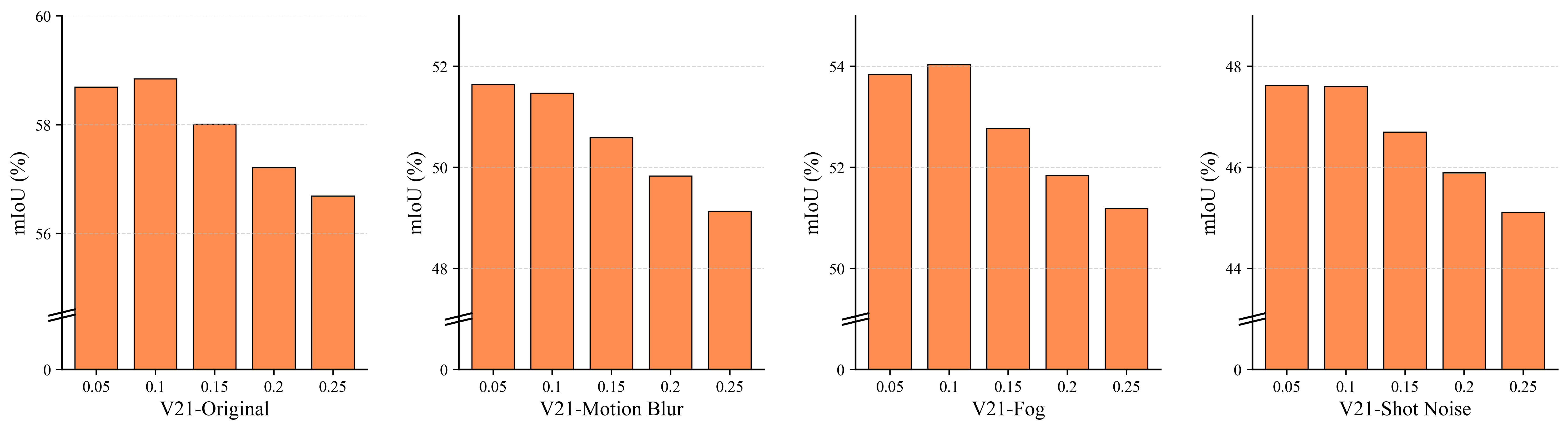}
    \caption{
        Sensitivity of DRA to the mask acceptance threshold $\tau_{m}$ on V21 dataset.
    }
    \label{fig:score_threshold}
\end{figure*}

\begin{figure*}[!t]
    \centering
    \includegraphics[width=\textwidth]{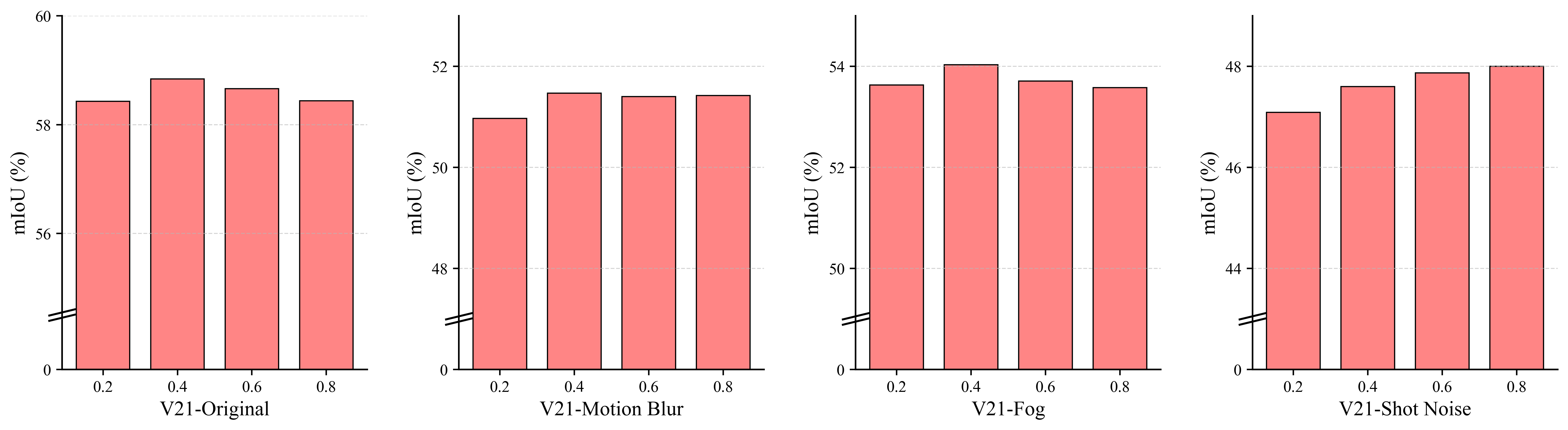}
    \caption{
        Sensitivity of DRA to the semantic–geometric weighting on V21 dataset.
    }
    \label{fig:semantic geometric weights}
\end{figure*}

\begin{figure*}[!t]
    \centering
    \includegraphics[width=\textwidth]{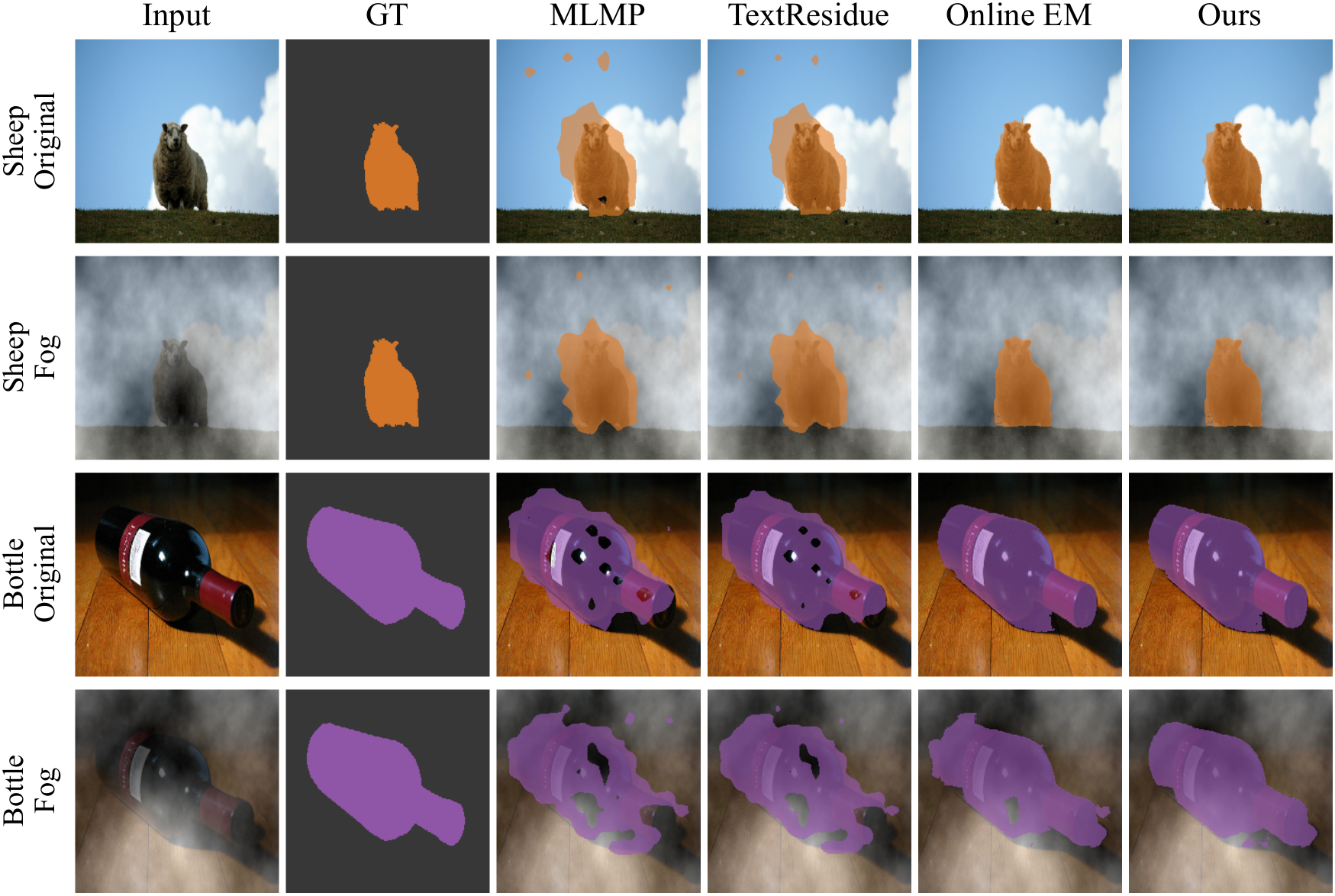}
    \caption{
    Qualitative ablation of TextResidue and Online EM under clean and fog-corrupted conditions.
    }
    \label{fig:ablation_vis}
\end{figure*}


Unless otherwise specified, we use the following default values $\beta_{KL}=0.01$, $\tau_{r}=0.3$, $\tau_{m}=0.1$, $\alpha_{s}=0.4$ and $\beta_{s}=0.6$ throughout all experiments. To assess the robustness of these choices, we conduct a sensitivity analysis on V21 under the original test setting and three representative corruption types, namely motion blur, fog, and shot noise. Figures \ref{fig:kl_coefficient} - \ref{fig:semantic geometric weights} report the effects of the KL regularization coefficient, relative response threshold, mask acceptance threshold, and semantic–geometric weighting, respectively. Overall, DRA exhibits limited sensitivity to moderate variations in these hyperparameters. The default configuration is therefore selected to provide consistently strong performance across clean and corrupted conditions, rather than to optimize for a particular corruption type or benchmark setting.

\noindent{\textbf{KL Regularization Coefficient ($\beta_{KL}$)}}. The KL regularization coefficient $\beta_{KL}$ in Eq. (25) of the main paper controls the deviation of the updated TextResidue policy from its pre-update distribution, thereby regularizing the magnitude of text-anchor adaptation. As shown in Figure \ref{fig:kl_coefficient}, varying $\beta_{KL}$ from 0.01 to 0.09 yields nearly identical mIoU across V21-Original, Motion Blur, Fog, and Shot Noise. This consistently flat performance profile indicates that DRA is largely insensitive to the precise regularization strength within the evaluated range. We therefore set $\beta_{KL}=0.01$, which is sufficient to discourage abrupt semantic drift while imposing minimal restriction on the adaptation of textual anchors to reliable evidence in the target domain. 

\noindent{\textbf{Relative Response Threshold ($\tau_{r}$)}}. The relative response threshold $\tau_{r}$ in Eq. (5) of the main paper determines the spatial locations retained to form category-specific response regions, which are subsequently converted into box prompts for mask generation. Figure \ref{fig:response_threshold} shows that performance remains stable when $\tau_{r}$ varies between 0.1 and 0.3, with the optimal value differing slightly across evaluation conditions. In contrast, increasing $\tau_{r}$ to 0.4 or 0.5 leads to a consistent performance reduction, particularly on V21-Original and Fog. This trend suggests that an overly restrictive threshold preserves only highly activated object regions and may discard weakly responding boundaries or fine structures, resulting in incomplete spatial supports. We adopt $\tau_{r}=0.3$, which lies within the stable performance regime and provides an effective compromise between suppressing low-confidence background responses and retaining sufficient object coverage.

\noindent{\textbf{Mask Acceptance Threshold ($\tau_{m}$)}}. The mask acceptance threshold $\tau_{m}$ in Eq. (10) of the main paper determines whether a candidate mask is admitted for reliable inner-token selection and subsequent distributional adaptation. As illustrated in Figure \ref{fig:score_threshold}, $\tau_{m}=0.05$ and 0.1 consistently achieve the strongest results across the four evaluation conditions, whereas performance degrades progressively as the threshold increases from 0.15 to 0.25. The decline is particularly evident under motion blur, fog, and shot noise, where corruption reduces the verification scores of otherwise informative masks. An excessively large $\tau_{m}$ therefore removes a substantial portion of useful regional evidence and limits the number of observations available to online EM and TextResidue. We select  $\tau_{m}=0.1$, which effectively rejects unreliable spatial supports while retaining a sufficient number of valid regions for stable online adaptation.

\noindent{\textbf{Semantic and Geometric Weights $\alpha_{s}$ and $\beta_{s}$}}. The semantic and geometric weights $\alpha_{s}$ and $\beta_{s}$ in Eq. (9) of the main paper regulate the relative contributions of semantic consistency and geometric reliability to candidate-mask verification, with $\beta_{s} = 1- \alpha_{s}$. Figure \ref{fig:semantic geometric weights} demonstrates that DRA remains robust as $\alpha_{s}$ varies from 0.2 to 0.8, with only moderate performance differences across the evaluated settings. The configuration $\alpha_{s}=0.4$ and $\beta_{s}=0.6$ achieves the best performance on V21-Original and Fog and remains close to the strongest configurations under Motion Blur and Shot Noise. Assigning slightly greater weight to geometric consistency is beneficial because visual–text similarity may become unreliable under corruption, whereas mask purity and response-region coverage provide complementary spatial evidence. At the same time, retaining a substantial semantic contribution prevents spatially coherent but semantically mismatched masks from being incorporated into the adaptation process. We therefore adopt the 0.4/0.6 weighting as a balanced and robust configuration across clean and corrupted conditions.

\section{Qualitative Analysis}

\subsection{Qualitative Component Ablation}

Figure~\ref{fig:ablation_vis} qualitatively complements the component ablation in Table~3 of the main paper, where Online EM and TextResidue individually improve upon the MLMP baseline, while their combination achieves the strongest performance across all five evaluated settings. Compared with MLMP, TextResidue helps reduce semantic confusion and suppress background activations by calibrating the textual anchors toward reliable target-domain evidence, whereas Online EM produces more spatially coherent object regions by modeling category-specific visual distributions. These effects are particularly evident under fog, where MLMP exhibits substantial foreground leakage around the sheep and pronounced internal inconsistencies in the bottle mask. Each component alleviates some of these errors, although incomplete boundaries or residual background responses may remain. The full DRA model combines their complementary benefits, yielding more complete object masks, cleaner contours, and less foreground expansion under both clean and fog-corrupted conditions. This visual comparison is consistent with the quantitative ablation results and suggests that visual distribution adaptation and cross-modal anchor calibration jointly contribute to robust dense prediction.

\subsection{Qualitative Visualization}
\begin{figure*}[!tp]
    \centering
    \includegraphics[width=\textwidth]{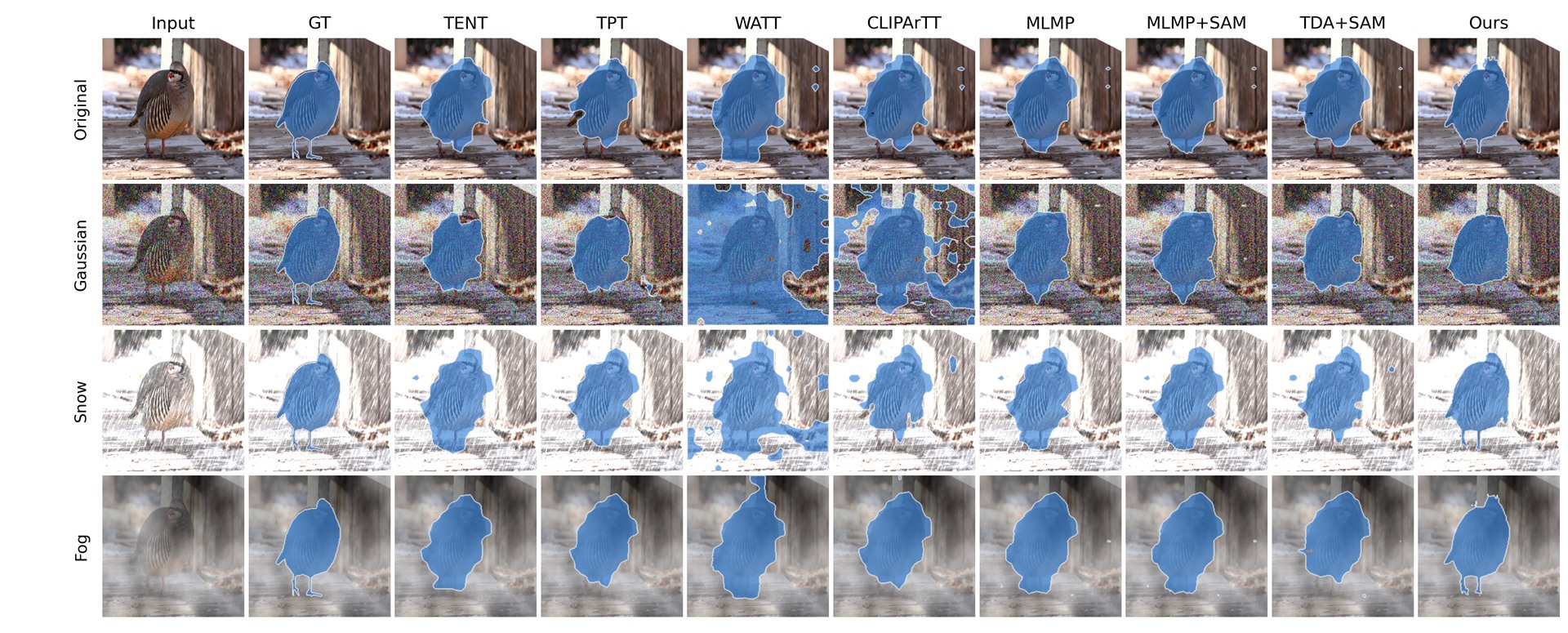}
    \caption{
        Qualitative comparison of DRA and seven baselines on an image of a bird. From top to bottom, the rows show the clean image and versions corrupted by Gaussian noise, snow, and fog.
    }
    \label{fig:Q1}
\end{figure*}

\begin{figure*}[!tp]
    \centering
    \includegraphics[width=\textwidth]{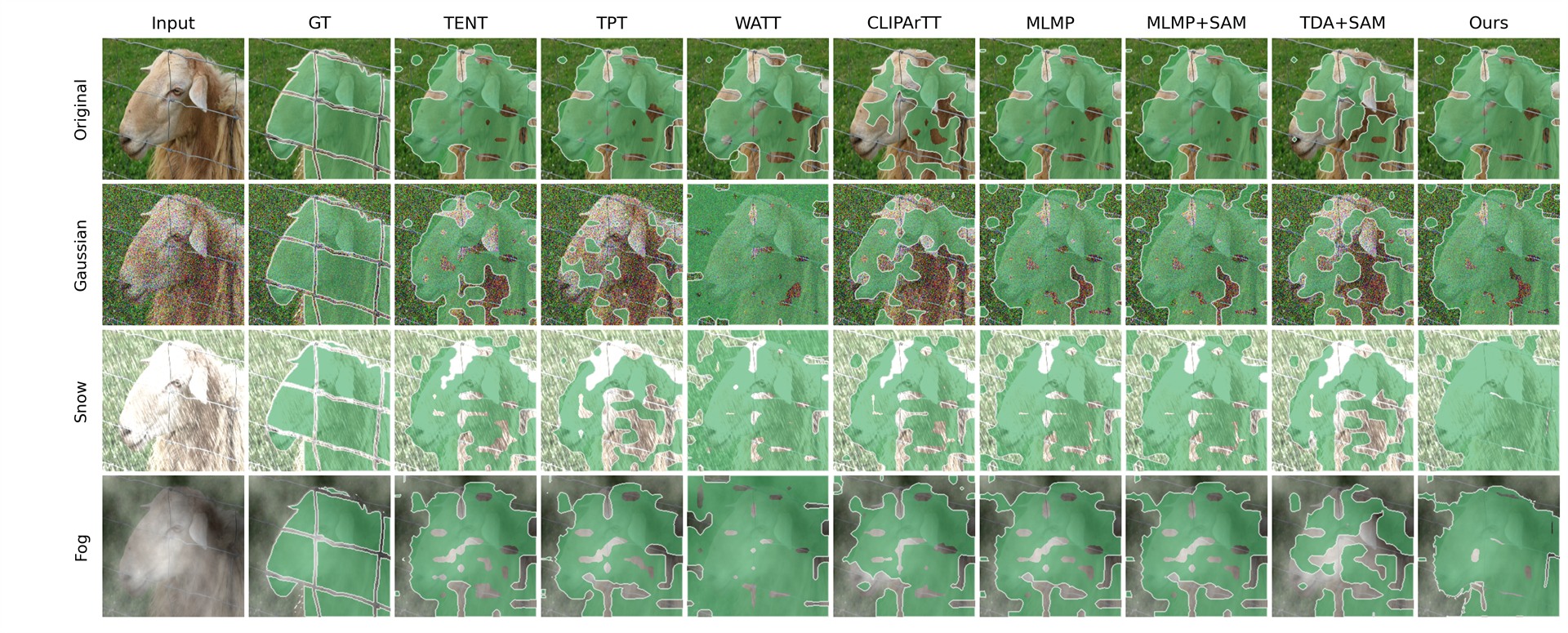}
    \caption{
        Qualitative comparison on a V21 image of an animal behind a fence under clean conditions, Gaussian noise, snow, and fog.
    }
    \label{fig:Q2}
\end{figure*}

\begin{figure*}[!tp]
    \centering
    \includegraphics[width=\textwidth]{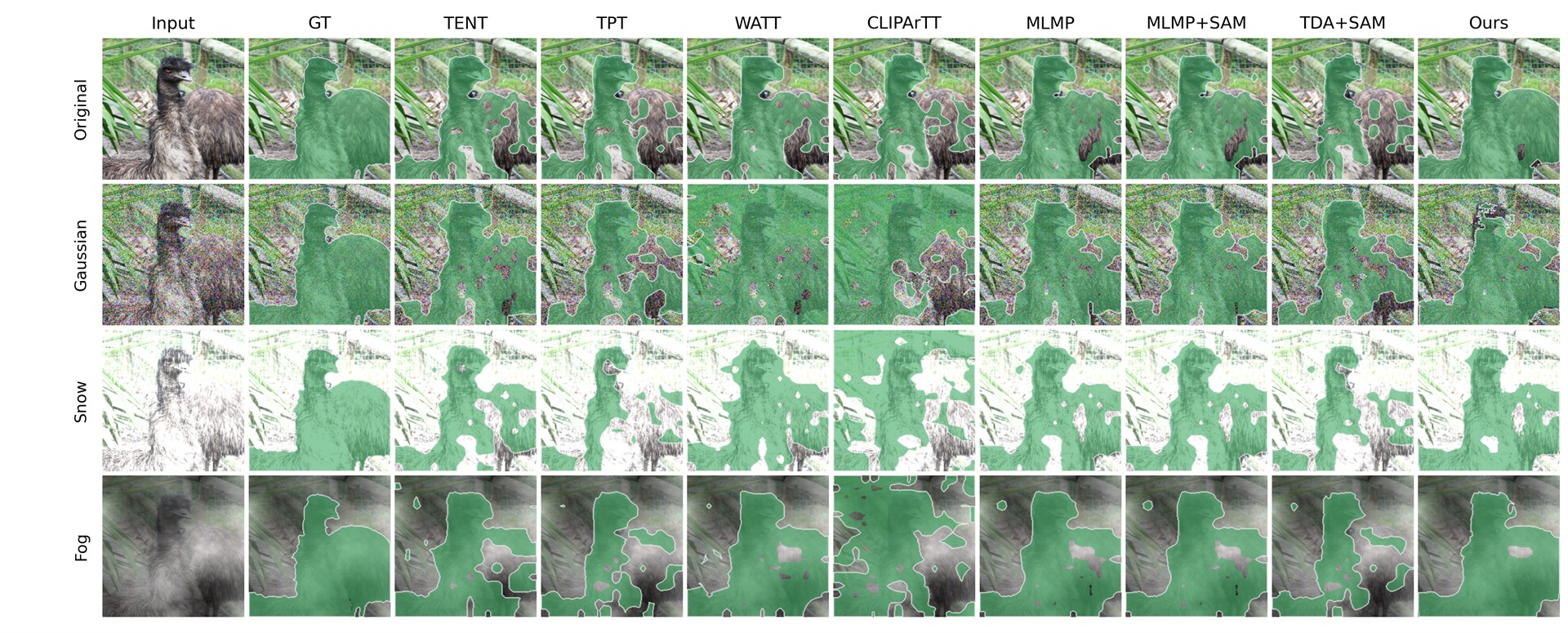}
    \caption{
Qualitative comparison of DRA and seven baselines on a bird in a outdoor scene. Rows show the clean image and its Gaussian noise, snow, and fog variants.
    }
    \label{fig:Q3}
\end{figure*}

\begin{figure*}[!tp]
    \centering
    \includegraphics[width=\textwidth]{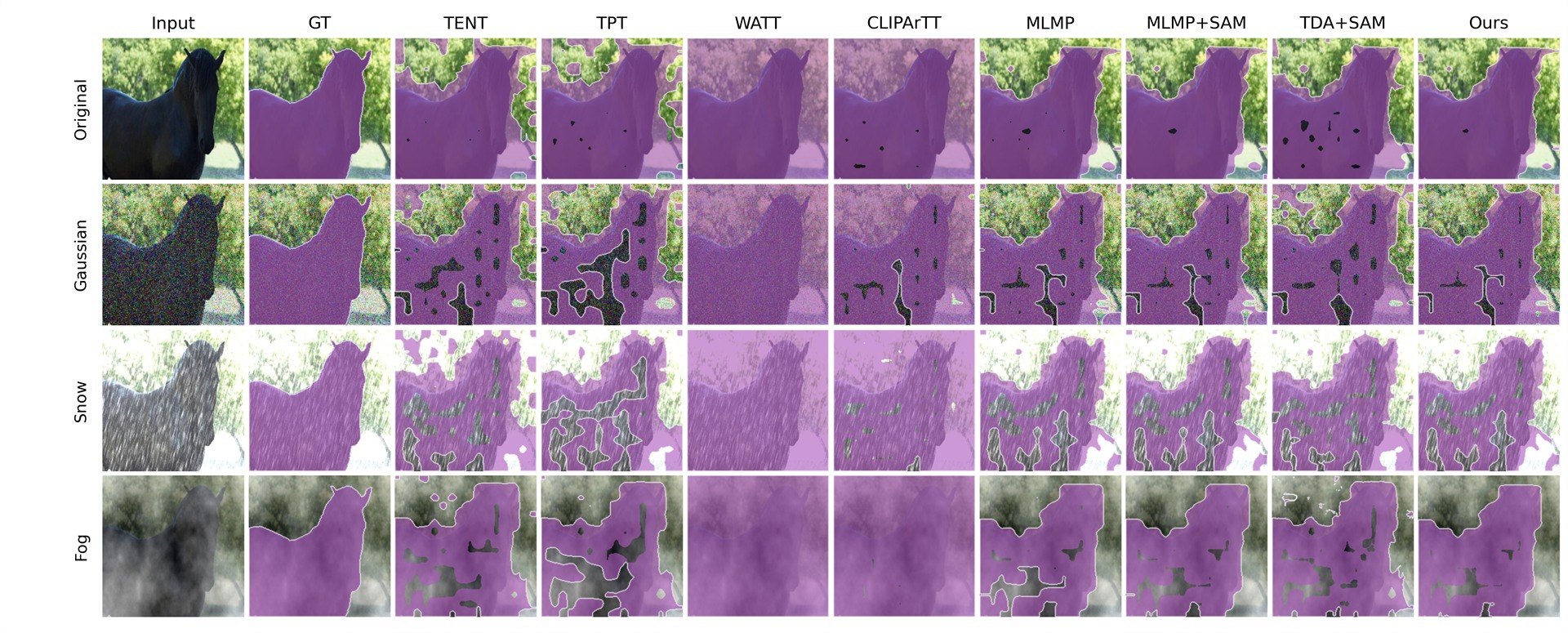}
    \caption{
Qualitative comparison of DRA and seven baseline methods on a horse in vegetation under clean and corrupted conditions. Rows show the clean image and its Gaussian noise, snow, and fog variants.
    }
    \label{fig:Q4}
\end{figure*}

Figures~\ref{fig:Q1}--\ref{fig:Q4} compare DRA with TENT \cite{wang2021tent}, TPT \cite{shu2022test}, WATT \cite{osowiechi2024watt}, CLIPArTT \cite{a2025clipartt}, MLMP \cite{noori2026test}, MLMP+SAM, and TDA+SAM \cite{karmanov2024efficient} on V21 and P59 under clean conditions and three types of corruption (Gaussian noise, snow, and fog). Across both datasets, DRA generally produces more complete and spatially coherent segmentation maps while reducing the fragmented predictions, internal holes, and background leakage observed in competing methods. These improvements are also evident under severe corruptions, suggesting that verified spatial supports and class-conditional distribution adaptation contribute to more reliable dense predictions.

Figure~\ref{fig:Q4} provides a representative example on P59, where a horse appears against a highly textured vegetation background. Under Gaussian noise, several methods, including TENT, TPT, CLIPArTT, MLMP+SAM, and TDA+SAM, produce fragmented regions or noticeable holes within the horse, whereas DRA recovers a relatively coherent foreground region, although some internal gaps remain. Under snow and fog, DRA also preserves much of the principal body structure, while some competing predictions become incomplete or extend into the background. This example illustrates the ability of DRA to maintain class-level spatial consistency in a challenging visual context.

\begin{figure*}[!tp]
    \centering
    \includegraphics[width=\textwidth]{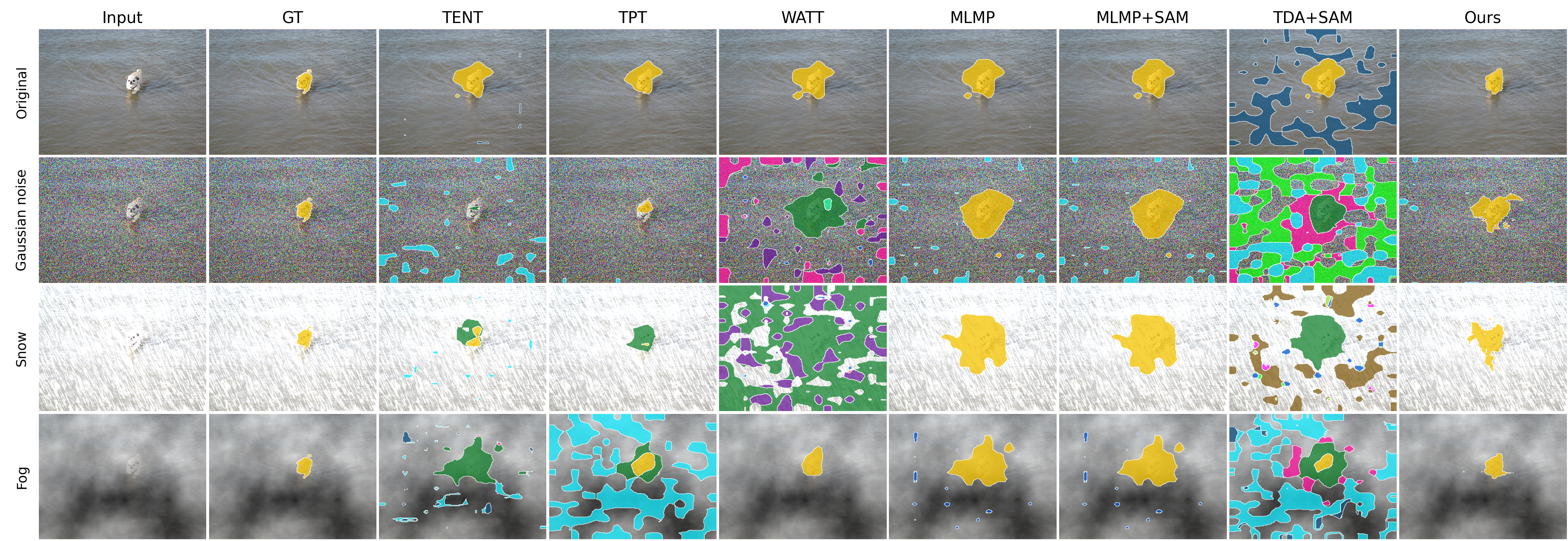}
    \caption{
        Qualitative comparison of DRA and six baselines on a small object in water under clean and corrupted conditions. Rows show clean, Gaussian noise, snow, and fog conditions.
    }
    \label{fig:Q5}
\end{figure*}

\begin{figure*}[!tp]
    \centering
    \includegraphics[width=\textwidth]{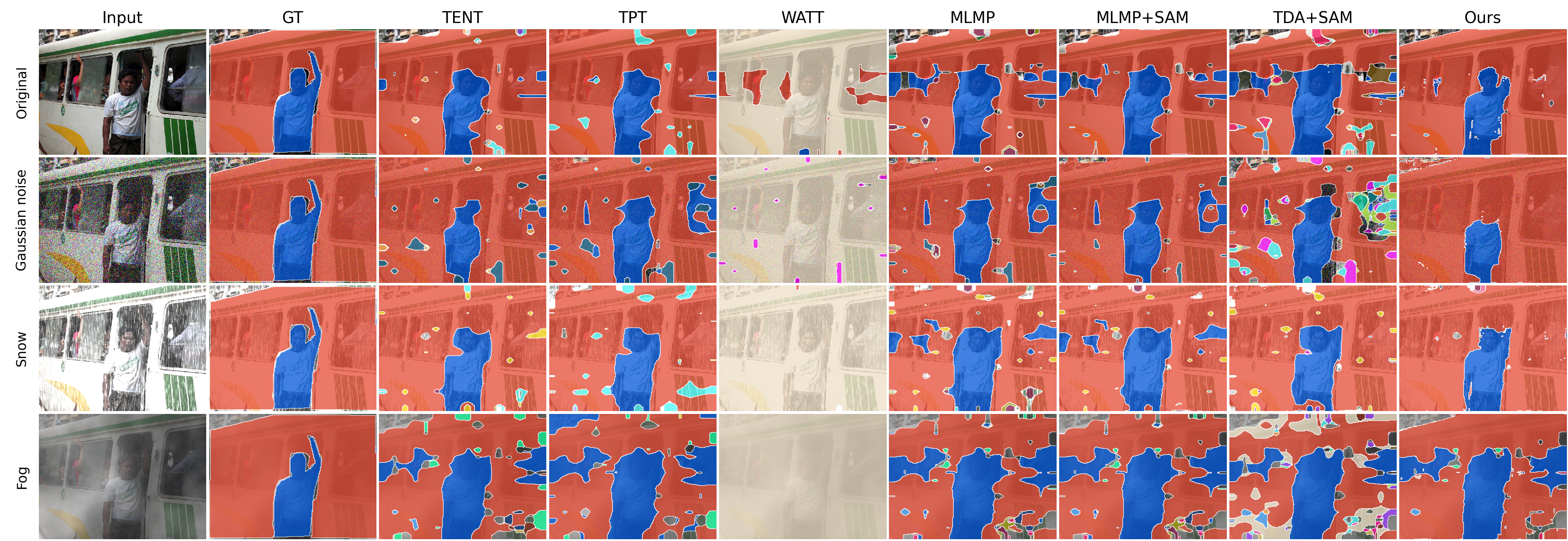}
    \caption{
       Qualitative comparison of DRA and six baselines in a multi-object scene containing a person and a vehicle. Rows show clean, Gaussian noise, snow, and fog conditions.
    }
    \label{fig:Q6}
\end{figure*}

To further evaluate DRA in challenging spatial settings, Figs.~\ref{fig:Q5} and~\ref{fig:Q6} show qualitative comparisons on a small-target scene and a multi-object scene, respectively. In Fig.~\ref{fig:Q5}, several baselines either overestimate the target region or fail to preserve it under corruption, whereas DRA produces more compact predictions that better match the ground truth. In Fig.~\ref{fig:Q6}, which contains co-occurring person and vehicle categories, DRA better preserves object regions and reduces spurious and fragmented predictions under several corruptions. These results further illustrate DRA's effectiveness in handling small objects and complex multi-category scenes under visual corruption.

\subsection{Failure Cases}

\begin{figure*}[!tp]
    \centering
    \includegraphics[width=\textwidth]{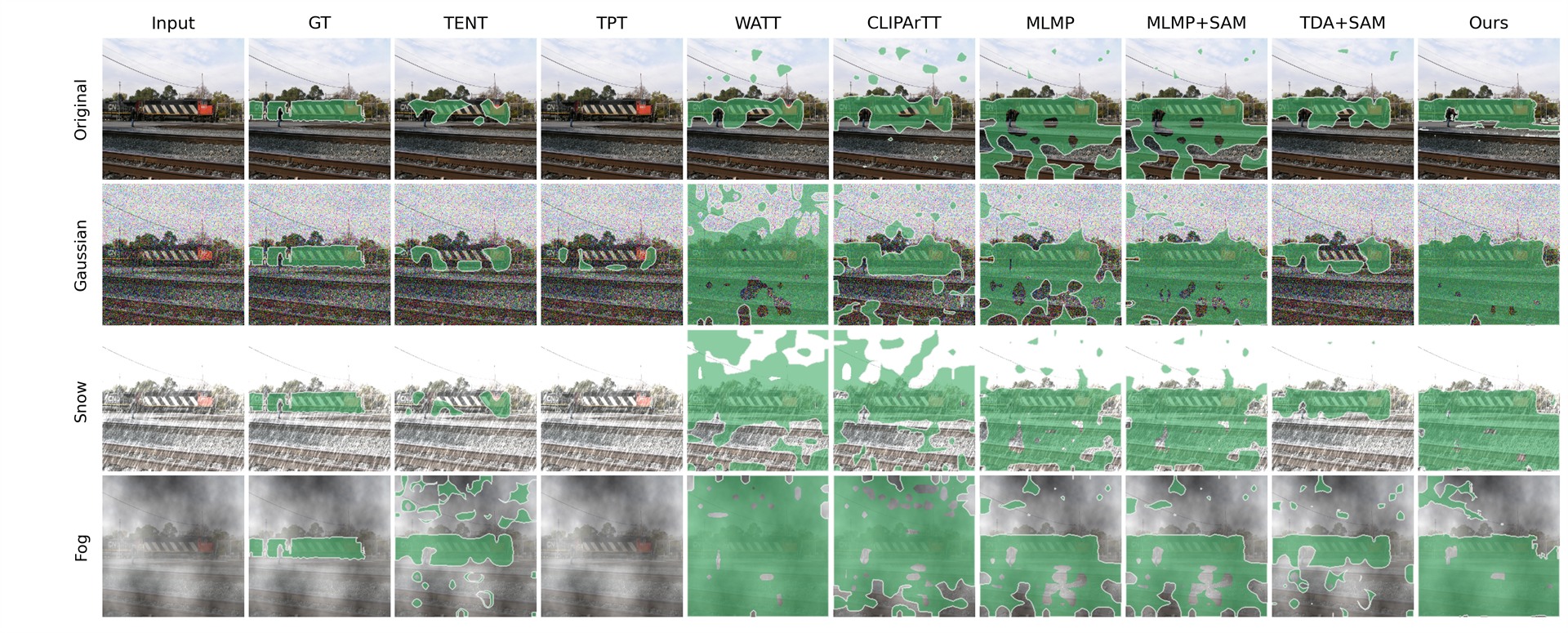}
    \caption{
       Failure case on V21. From top to bottom, the rows show the clean image and versions corrupted by Gaussian noise, snow, and fog.
    }
    \label{fig:F1}
\end{figure*}

\begin{figure*}[!tp]
    \centering
    \includegraphics[width=\textwidth]{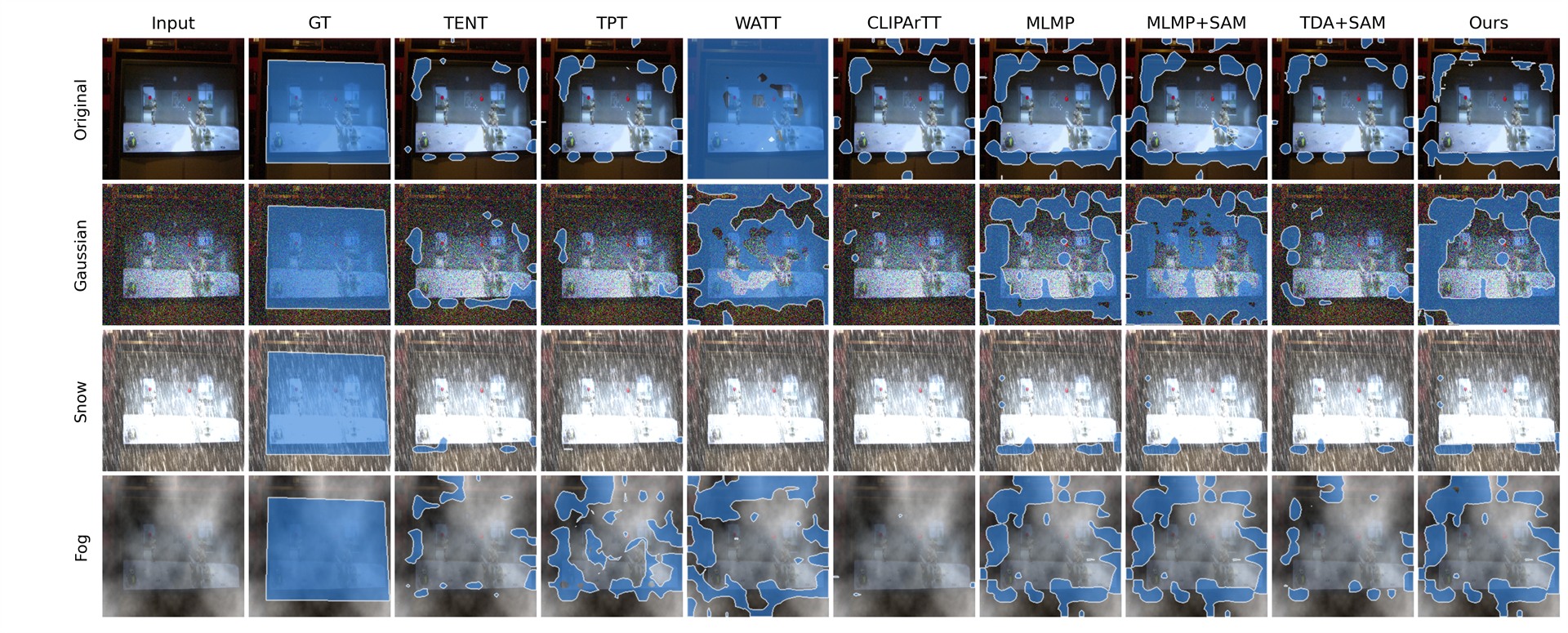}
    \caption{
        Failure case on P59. From top to bottom, the rows show the clean image and versions corrupted by Gaussian noise, snow, and fog
    }
    \label{fig:F2}
\end{figure*}

Figures \ref{fig:F1} and \ref{fig:F2} present representative failure cases on V21 and P59, corresponding to the train and tvmonitor categories, respectively. In Figure \ref{fig:F1}, the train has a long and narrow structure and is surrounded by rails and visually similar linear patterns. Under Gaussian noise, snow, and fog, the initial category responses become weak or spatially diffuse, leading to incomplete or background-contaminated mask proposals. Consequently, DRA may miss parts of the train or incorrectly extend the foreground into adjacent regions. In Figure \ref{fig:F2}, the tvmonitor appears in a low-contrast indoor scene containing multiple bright and rectangular structures. Severe corruption weakens its semantic distinction from the background, causing inaccurate spatial support and semantically mixed token observations. These cases suggest that DRA remains dependent on sufficiently reliable initial response regions and mask proposals. When the admitted regional evidence is incomplete or ambiguous, subsequent distributional adaptation may not fully recover the correct segmentation.


